\documentclass[journal]{IEEEtran}
\usepackage{amsmath,amsfonts}
\usepackage{array}
\usepackage[caption=false,font=normalsize,labelfont=sf,textfont=sf]{subfig}
\usepackage{textcomp}
\usepackage{url}
\usepackage{verbatim}
\usepackage{graphicx}
\usepackage{cite}
\usepackage[T1]{fontenc}
\usepackage{rotating}
\usepackage{booktabs}
\usepackage{array}
\usepackage{siunitx}
\usepackage{pifont}
\usepackage{stfloats}
\usepackage[hidelinks]{hyperref}
\usepackage[dvipsnames]{xcolor}
\usepackage{tabularx}
\usepackage{xcolor}

\newcommand{\cmark}{\ding{51}}%
\newcolumntype{C}[1]{>{\centering\arraybackslash}p{#1}} 

\begin{document}
\pagestyle{empty}
\bstctlcite{IEEEexample:BSTcontrol}
\title{Some Robots Downstairs: Do robots have a place in Sterile Processing?}

\author{Raghavasimhan Sankaranarayanan$^{1}$, Mohammad Hadi Masoudi$^{1}$, Justin Fordeck$^{2*}$, Paul Stuart$^{3*}$, Nicholas Ahn$^{4*}$, Jiyoung Noh$^{5*}$, Jan Heibeyn$^{6*}$, Seokhwan Jeong$^{7*}$, Arno Sungarian$^{8*}$, Yash Chitalia$^{1*}$
\thanks{$^{1}$Department of Mechanical Engineering, University of Louisville, Louisville, KY, USA, \quad
$^{2}$Sterile Processing Department, University of Louisville - Health, Louisville, KY, USA, \quad
$^{3}$Sterile Processing Department, Saint Vincent's Hospital, Worcester, MA, USA, \quad
$^{4}$Department of Orthopedic Surgery, University of Louisville, Louisville, KY, USA, \quad
$^{5}$Yonsei Cancer Center, Severance Hospital, Yonsei University Health System, Seoul, Republic of Korea, \quad
$^{6}$Chair of Medical Engineering, RWTH Aachen University, Aachen, Germany, \quad
$^{7}$Department of Mechanical Engineering, Sogang University, Seoul, Republic of Korea, LORVAN AI Co., Ltd., Seoul, Republic of Korea\quad
$^{8}$Department of Neurological Surgery, University of Massachusetts, Worcester, MA, USA.\\Corresponding Author: Yash Chitalia \\({\tt \small yash.chitalia@louisville.edu})\\
$^{*}$Indicates senior authorship.}%
}%

\maketitle
\thispagestyle{empty}

\begin{abstract}
The Sterile Processing Department (SPD) is one of the most critical yet persistently under-automated components of hospital operations, responsible for reprocessing reusable surgical instruments. 
While robotics and automation have become deeply integrated into operating rooms, their adoption within the SPD remains limited, despite the growing demands for efficiency, workload reduction, and safety. 
This gap is reinforced by the historical undervaluation of the SPD labor, which has limited visibility, investment, and technological adoption.
This paper presents a narrative review of robotics and automation relevant to sterile processing, covering systems designed for the SPD as well as adjacent domains, including surgical robotics, that are adaptable to the SPD environments. 
We analyze the sterile processing workflow and review technologies across key stages: decontamination, inspection, tray assembly, sterilization, storage, and transportation, with emphasis on perception and manipulation challenges arising from clutter, instrument variability, and contamination. 
Relevant datasets are also examined from the context of sterile processing.
The review identifies prevailing limitations in current research, including task-isolation, end-to-end integration, validation under real sterile processing conditions, and human-robot interaction. 
Rather than advocating full automation, this work argues for selective and hierarchical task augmentation, complementing human expertise, and supports clinically viable deployment.
\end{abstract}


\section{Introduction}
\label{sec:intro}
The Sterile Processing Department (SPD) in a hospital is responsible for the cleaning, inspection, assembly, and sterilization of surgical instruments prior to their use in the Operating Room (OR). 
Ensuring instrument sterility is a fundamental requirement for patient safety, as contaminated instruments serve as a direct source of pathogenic transmission that can lead to severe postoperative infections, complications, and, in some cases, death~\cite{Manikonda2025}. 
Failures in sterilization and infection control are a primary contributor to healthcare-associated infections (HAIs), which patients contract during the course of medical treatment~\cite{hung2020using}. 
Among these, surgical site infections (SSIs) remain one of the most prevalent and dangerous complications associated with the use of inadequately reprocessed surgical instruments~\cite{Manikonda2025}. 
Beyond patient safety, proper sterile processing plays a critical role in reducing postoperative complications, shortening hospital stays, and mitigating downstream healthcare costs arising from additional interventions and corrective procedures~\cite{Manikonda2025}. 
\textcolor{black}{Although advances in sterilization technologies have significantly improved surgical outcomes and enabled increasingly complex and invasive procedures to be performed with greater confidence in patient safety, persistent challenges in instrument reprocessing continue to pose risks to infection control and overall surgical reliability~\cite{alfa2019medical}.}
Improving reliability and consistency necessitates the adoption of technological interventions such as automation, which can enforce standardized, repeatable processes across complex clinical workflows, especially in the SPD.

Robotic systems have become an integral component of modern medicine, particularly within ORs, where their role has expanded well beyond standalone surgical manipulators. 
Early adoption focused primarily on surgeon-controlled robotic platforms for minimally invasive procedures~\cite{simorov2012review, vitiello2012emerging}. 
However, recent advances have driven a transition toward robotic operating rooms composed of multiple coordinated robot subsystems. 
These include surgical robots, robotic microscopes, robotic operating tables, arm-support systems, scrub nurses, and intelligent lighting, all working alongside advanced imaging and navigation technologies.
Integrated architectures such as SCOT~\cite{masamune2018development} and AMIGO~\cite{kacher2013advanced}, as well as surgical robots such as \textcolor{black}{da Vinci~\cite{turchetti2012economic}}, Mako robotic arm~\cite{roche2021mako}, demonstrate how robots can enhance surgical precision, reduce surgeon fatigue, improve workflow efficiency, and support real-time data fusion and decision making. 
\textcolor{black}{There has also been increased attention in hospitals for sterilization as well as cleaning robots, especially after the Coronavirus pandemic~\cite{yang2020combating, gao2021progress}.}
Collectively, these developments position robotics not merely as surgical tools, but as foundational enablers of safer and more efficient clinical workflows~\cite{sun2021robotic}. 

Despite significant advances in robotic integration across ORs and perioperative environments, the SPD remains a predominantly manual, multi-stage operation, where limitations in current practices often result in several shortcomings such as tray overcrowding, elevated risks of HAIs, broken or missing instruments, and substantial physical and cognitive burden on the SPD technicians due to staff shortages and high turnovers~\cite{Manikonda2025, hung2020using, macola2025analysis, cichos2017cost, al2025surgical}.
These shortcomings motivate this work and are further discussed in Section~\ref{sec:motivation}.

\begin{figure*}[htb]
    \centering
    \includegraphics[width=\textwidth]{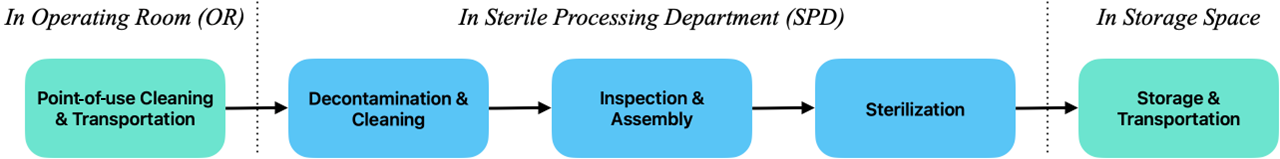}
    \begingroup
    \makeatletter
    \let\old@makecaption\@makecaption
    \long\def\@makecaption#1#2{%
      \footnotesize
      \setbox\@tempboxa\hbox{#1.~#2}%
      \ifdim\wd\@tempboxa>\hsize
        \hbox to\hsize{\hfil\parbox{\hsize}{\centering #1.~#2}\hfil}%
      \else
        \hbox to\hsize{\hfil\box\@tempboxa\hfil}%
      \fi}
    \caption{Sterile processing phases showing each stage as distinct blocks, following a one-way workflow}
    \let\@makecaption\old@makecaption
    \makeatother
    \label{fig:spd_workflow}
    \endgroup
\end{figure*}

\subsection{Sterile processing workflow}
\label{sec:workflow}
The SPD is responsible for the cleaning, decontamination, inspection, assembly, sterilization, and storage of reusable surgical instruments and devices. 
The primary goal of the SPD is to break the chain of infections by restoring contaminated surgical instruments to a safe condition for patient use. 
\textcolor{black}{To manage sterile processing efficiently, the department follows a strict one-way workflow to prevent cross-contamination: decontamination, assembly, and finally to sterilization~\cite{HOLMES2020443}.} \textcolor{black}{Fig.~\ref{fig:spd_workflow} shows a typical SPD workflow representing the main stages of the process.}
The first step after every surgery is to pre-clean (a.k.a. point-of-use cleaning) the instruments. 
This includes wiping, flushing, applying transport gels, and fully opening instruments by unlocking ratchets and other locking mechanisms.
These are necessary steps, typically done inside the OR but are often overlooked.
Pre-cleaning removes visible debris and prevents blood from congealing to a paste-like consistency that makes it harder to remove later.

\subsubsection{Decontamination and Cleaning}
\begin{figure}[htb]
    \centering
    \includegraphics[width=\columnwidth]{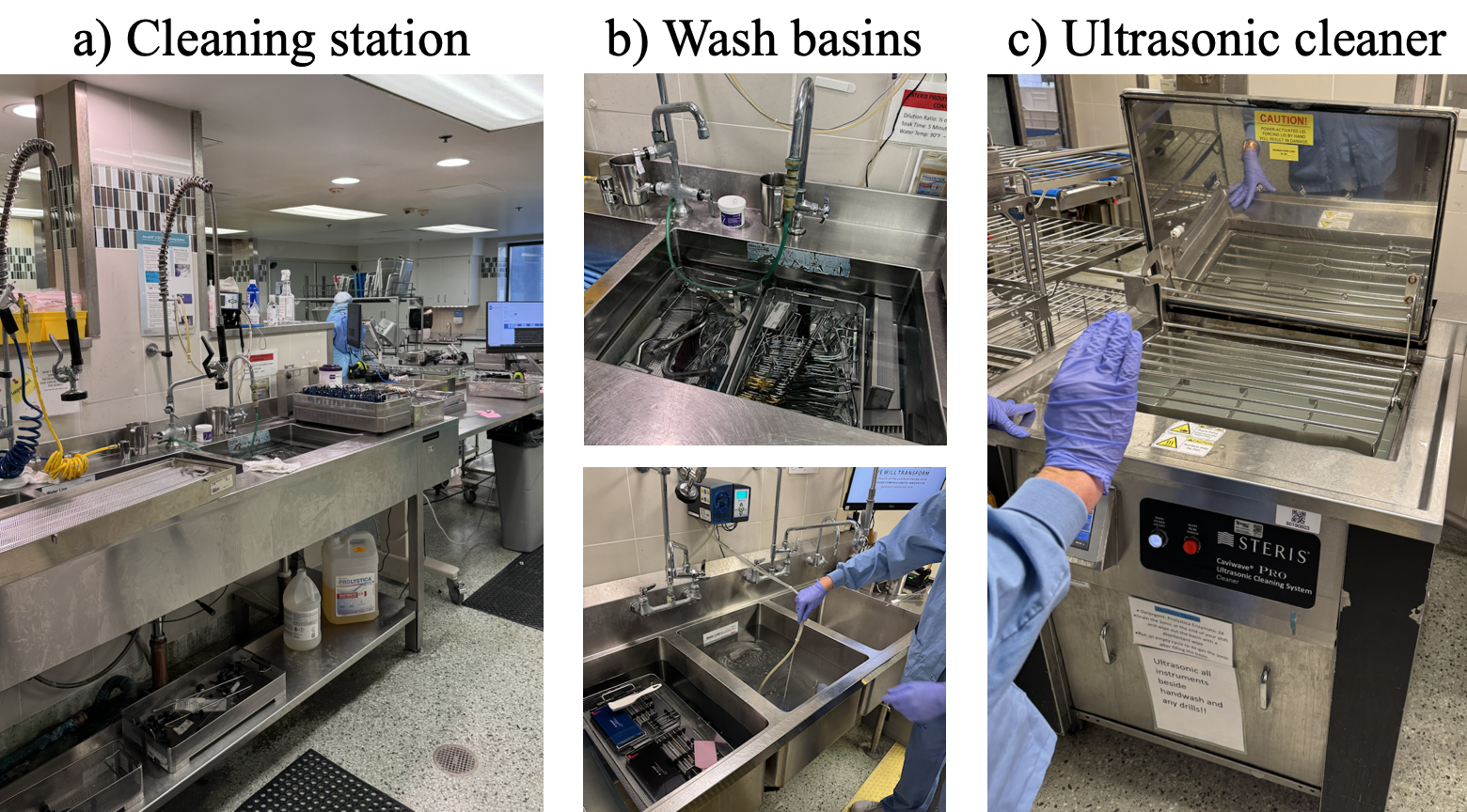}
    \caption{The cleaning station (a) showing wash basins (b), and ultrasonic cleaner (c)}
    \label{fig:cleaning}
\end{figure}
The SPD workflow begins in the decontamination area, where pre-cleaned instruments are received from the OR. 
Sometimes the instruments are thrown back into the tray after final counting in the OR~\cite{maurer2012sterile}, and the instruments have to be manually disassembled or opened before the cleaning process is carried out.
The decontamination area is physically isolated from the rest of the department to minimize the spread of contamination.
This area is classified as bio-hazardous and requires specialized Personal Protective Equipment (PPE) for the staff to maintain safety and hygiene~\cite{maurer2012sterile}.
This step in the SPD is crucial because sterilants will not penetrate debris left on instruments.
Each instrument has specific cleaning steps that depend on the type of contaminant and the instrument's design, as dictated by the manufacturer's Instruction for Use (IFU) and the Food and Drug Administration (FDA) guidelines.
The goal is to reduce the microbial load and remove organic and inorganic matter that could interfere with the sterilization process~\cite{maurer2012sterile}. 
Fig.~\ref{fig:cleaning} shows the cleaning station~(a), wash basins for water and enzyme baths~(b), and an ultrasound cleaner~(c), within the decontamination area.
The cleaning process typically involves a combination of manual brushing followed by a water flush and enzyme baths to remove bioburden, bone cement, and foreign materials, and automated mechanical cleaning using ultrasonic cleaners and washers. 
The ultrasound cleaning process utilizes high-frequency sound waves to create acoustic cavitation bubbles and tries to forcefully scrub away dirt from the gaps and internal channels~\cite{HOLMES2020443}. 
At last, the tools are loaded into automated washers, which use a cycle, typically consisting of flushing, washing with detergents, rinsing, and thermal disinfection to reduce the microbial load~\cite{HOLMES2020443, maurer2012sterile}.

\subsubsection{Inspection and Assembly}
\begin{figure}[htb]
    \centering
    \includegraphics[width=\columnwidth]{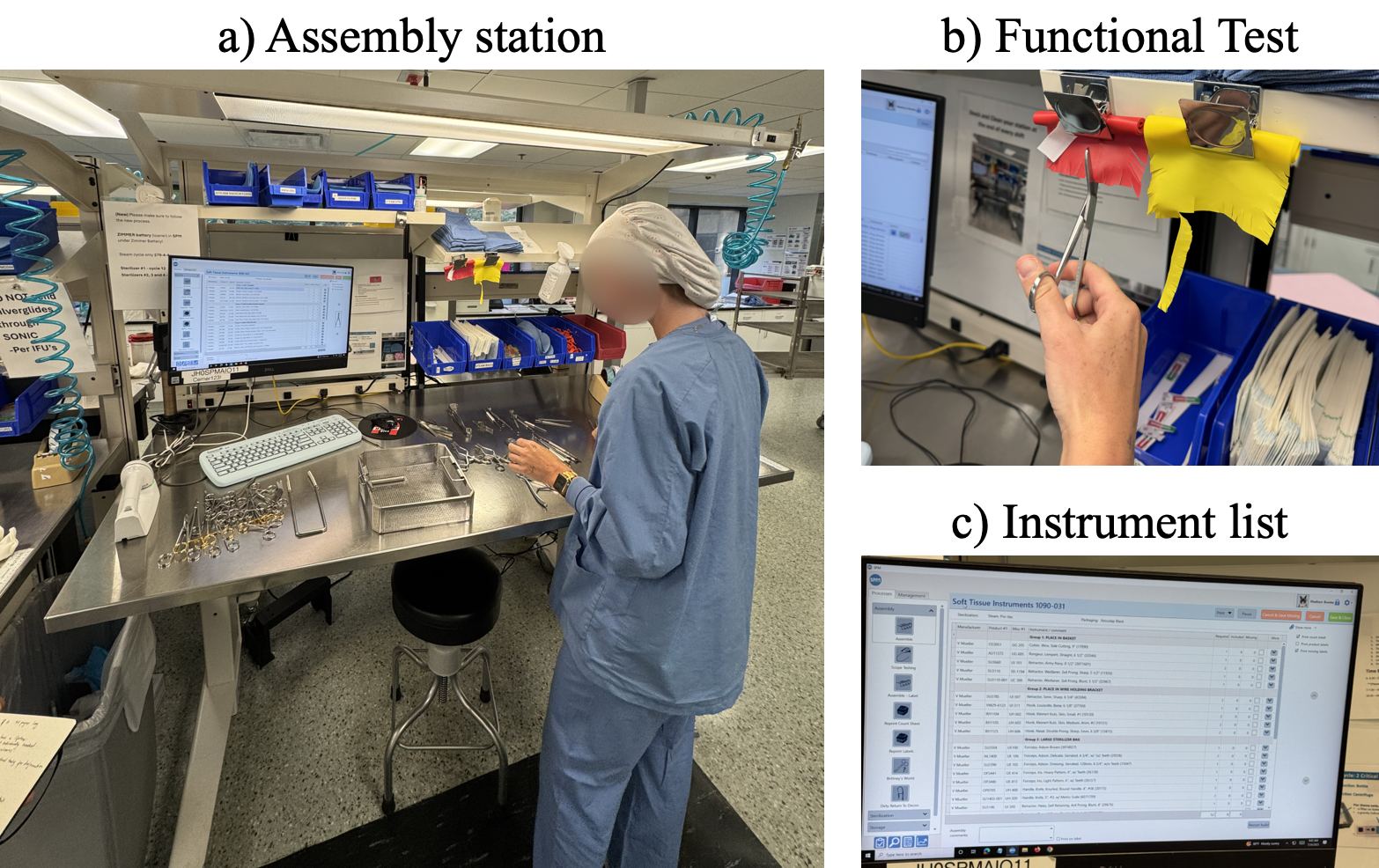}
    \caption{The assembly station showing an SPD technician preparing and testing instruments during assembly, following the instrument list}
    \label{fig:assembly}
\end{figure}

After instruments are cleaned and thermally disinfected, they are transferred by pass-through windows to the inspection and assembly area. 
In this area, technicians manually inspect instruments for cleanliness, deformation, and functionality. 
\textcolor{black}{Fig.~\ref{fig:assembly}.a depicts an SPD technician at an assembly station, inspecting instruments for functionality (Fig.~\ref{fig:assembly}.b) and assembling an instrument tray, by referencing an instrument list (seen in Fig.~\ref{fig:assembly}.c).}
They largely use visual inspection, but also use chemical and protein tests for specialized instruments, such as scopes, to validate the absence of retained debris. 
If the tests fail, the instrument is sent back to the cleaning station, where they go through the cleaning cycle again.
Inspection also includes functional tests such as tests for tool sharpness and alignment.
The inspection phase is demanding and susceptible to interruption. 
Inspection failures can arise from skipped or incomplete checks, missed instruments, or undetected contamination, driven by limited workstation space and production pressure, particularly for high-density trays, which can lead to mixing of inspected and uninspected instruments despite technicians’ experience~\cite{alfred2021work}.
After inspection, instruments are assembled into specific tray configurations according to the surgeons' preferences and the surgical procedure.
The instruments are packaged using sterilization wrap or rigid containers to maintain sterility.

\subsubsection{Sterilization}
\begin{figure}[htb]
    \centering
    \includegraphics[width=\columnwidth]{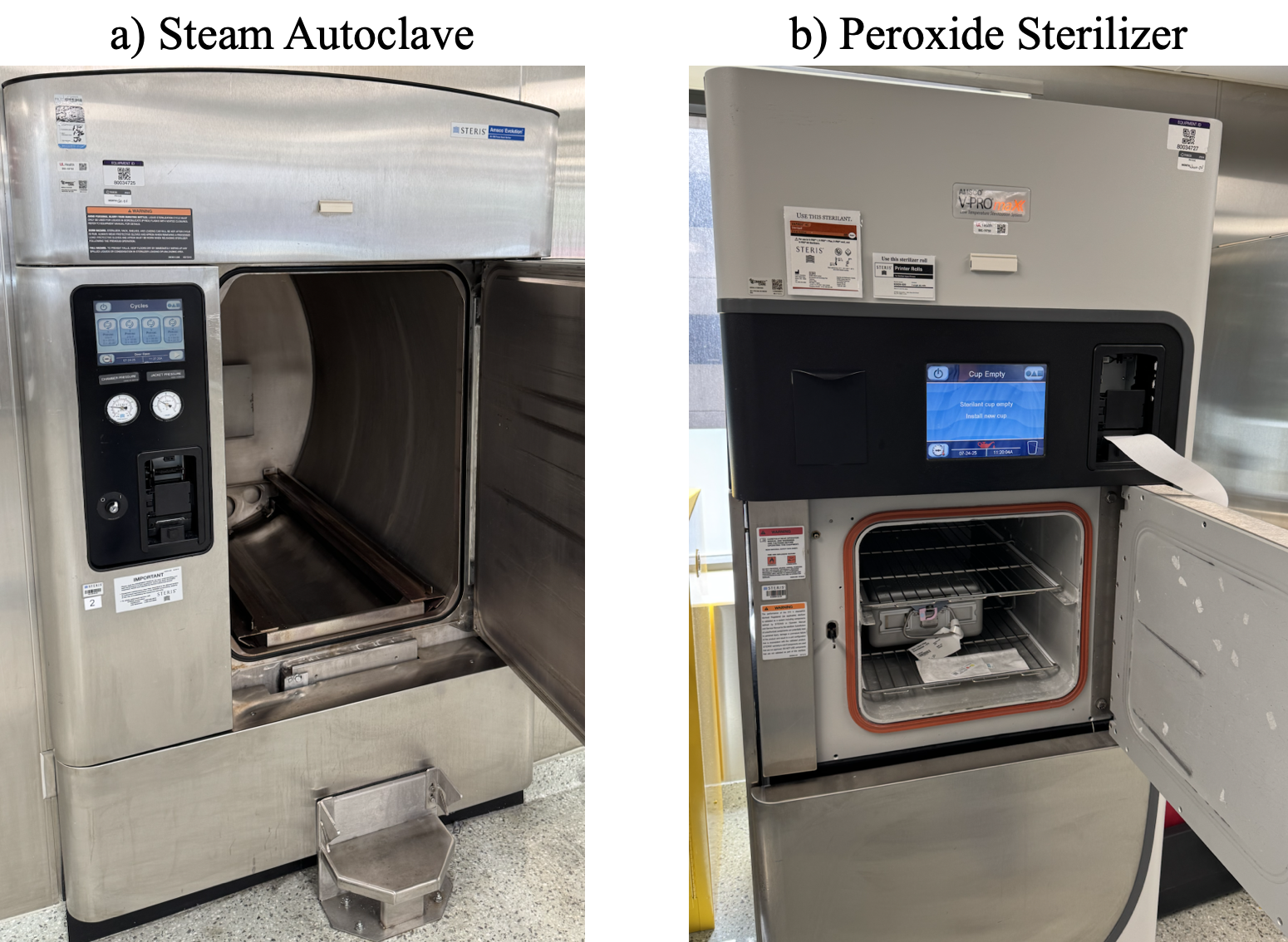}
    \caption{a) High temperature sterilizer, b) Low temperature sterilizer}
    \label{fig:sterilizers}
\end{figure}
Packaged trays are then transported to the sterilization area. 
There are two common types of sterilizers used. These are the steam autoclave or the high temperature sterilizers, shown in Fig.~\ref{fig:sterilizers}.a, which operate at \textcolor{black}{132\,$^{\circ}$C (270\,$^{\circ}$F)} and the hydrogen peroxide sterilizers (commonly shortened as peroxide sterilizers), shown in Fig.~\ref{fig:sterilizers}.b, which sterilize at lower temperatures. 
The most common form of sterilization is steam sterilization, while low-temperature sterilization is used for heat-sensitive devices. 
The sterilization cycle is validated using physical, chemical, and biological indicators to ensure that the necessary lethality conditions for microbial destruction are met~\cite{Manikonda2025}.
The duration of sterilization depends on the type of sterilizer. 
The process nominally takes about 4 hours as the tray needs to cool down to \textcolor{black}{24\,$^{\circ}$C (75\,$^{\circ}$F)} after sterilization before they are transferred to the storage area. However, during high-demand scenarios, technicians can process it as quickly as less than 30 minutes.
In response to accidental contamination, Immediate Use Steam Sterilization (IUSS), formerly referred to as \textit{flash sterilization}, is often employed; however, this practice raises concerns from occasional omission of essential steps such as pre-cleaning, decontamination, weighing, and biologically verified sterilization cycles~\cite{eberhardt2024multidisciplinary}.

\subsubsection{Storage and Transportation}
The final phase involves the storage of sterile trays. In the sterile storage zone, environmental controls (temperature, pressure, and humidity) are strictly monitored to prevent the compromise of sterile barriers. Trays remain here until they are requested for surgery. The coordination of this inventory often depends on complex information communicated between the SPD and the OR, where desynchronization can lead to case delays and urgent reprocessing requests~\cite{hionis2023mapping}.

\subsection{Motivation}
\label{sec:motivation}
\begin{figure}[htb]
    \centering
    \includegraphics[width=\columnwidth]{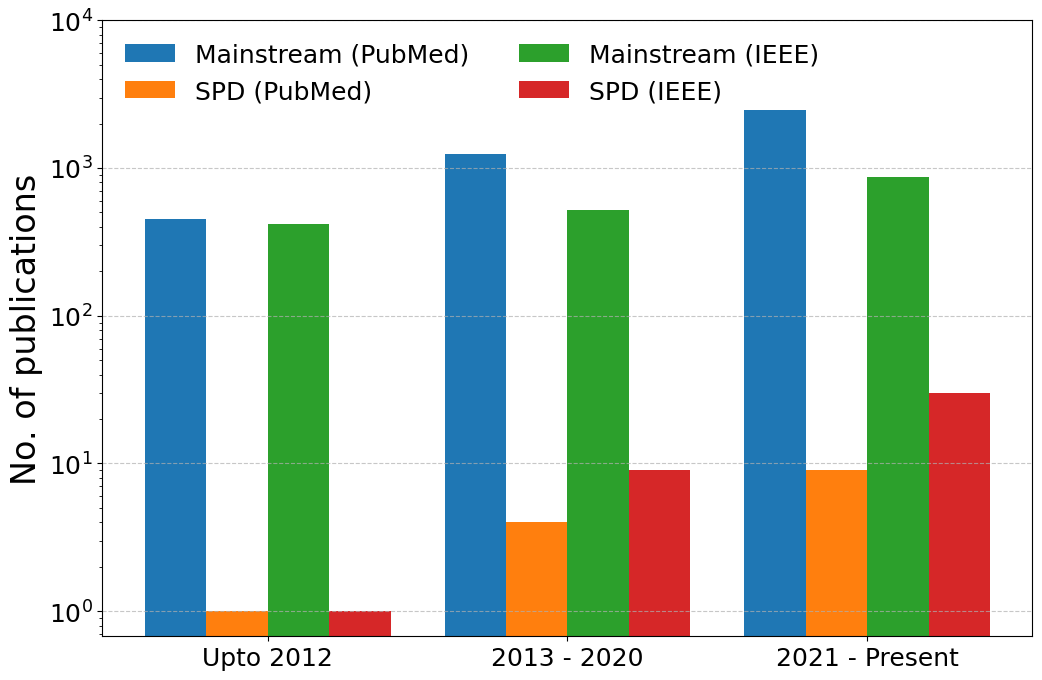}
    \caption{PubMed and IEEE indexed publication count for mainstream medical robotics and robotics/automation in SPD by period.}
    \label{fig:pubmedTrend}
\end{figure}

Even though robots have found their way in the OR, replacing mundane as well as extensively complicated aspects of a surgery, the SPD remains a predominantly manual, multi-stage operation.
Research in this area is growing but is still sparse compared to mainstream medical and surgical robotics, despite the SPD’s direct impact on surgical safety, efficiency, and cost.
Fig.~\ref{fig:pubmedTrend} compares the research attention between mainstream medical robotics and robotics/automation in SPD for PubMed and IEEE indexed publications. Because this work represents a narrative rather than a systematic review, an exhaustive search methodology is not detailed; however, the broad search strategy used some keywords in  both databases. For mainstream medical robotics, the search terms included variations of surgical robot and robot-assisted surgery. The SPD-related search, on the other hand, required both departmental contexts (e.g., sterile processing, \textcolor{black}{central sterile supply department (CSSD)}, decontamination, surgical instruments) and technological terms (e.g., robotics, manipulator, tracking, \textcolor{black}{radio-frequency identification (RFID)}). Because terms such as "decontamination" are inherently broad, the initial search queries returned a large volume of unrelated literature. The results were manually filtered to separate research strictly focused on robotic handling, tracking, and reprocessing of surgical instruments. As the data illustrates, the disparity between the two fields is considerable. This gap has persisted over decades, and this shows that despite the rapid expansion of mainstream medical robotics, automation within the sterile processing workflow remains a critically marginalized area of research. 

Existing reprocessing workflows, in addition to sterilization challenges, rely heavily on human labor, which leads to inefficiency, safety risks, as well as physical and cognitive burden on SPD technicians.

\subsubsection{Process inefficiency}
A core inefficiency in the current sterile processing workflows arises from persistent tray over-crowding and redundant instrument processing.
Multiple studies report instrument utilization rates below 20\% across surgical specialties~\cite{stockert2014assessing,mhlaba2015surgical,knowles2021data}, indicating that most instruments undergo full cleaning, inspection, and sterilization cycles even when they are not used.
This redundancy generates considerable environmental waste and unnecessary labor costs, necessitating tray optimization combined with physical automation to reduce the upstream burden on the SPD staff~\cite{van2024optimising,eussen2025reducing}.
It was further shown in~\cite{ahmadi2023data} that configuration models can address these inefficiencies, but still in the real world, instrument trays remain overloaded. 
This gap between analytical optimization and physical execution motivates automation that extends beyond planning, into material handling and assembly.
Manual inspection and assembly further degrade reliability, with missing or broken instruments often detected only when trays are opened in the OR, causing case delays and workflow disruptions~\cite{cichos2017cost, Manikonda2025}.
\subsubsection{\textcolor{black}{Decontamination challenges}}
Beyond planning and assembly, decontamination itself presents additional challenges as instrument geometries continue to increase in complexity.
It was also observed that even with repeated cleaning cycles, bioburden levels rarely reach zero using standard methods, and this shows that the complex internal shapes of these devices exceed the capabilities of manual brushing and standard ultrasonic cleaning~\cite{Saito2017}.
The decontamination process is becoming increasingly challenged due to the growing structural complexity of modern surgical instruments.
The Spaulding classification system traditionally governs the effectiveness of decontamination. 
However, recent reviews argue that this framework is increasingly insufficient for modern, complex medical devices, and this creates a need for automated, robust cleaning methods and real-time monitoring to alleviate patient risk~\cite{ROWAN2023162976}. 
The difficulty in manual processing also affects quality assurance and equipment validation. 
In an evaluation of commercially available cavitation testing products, it was shown that three out of four indicators yielded false-positive results when subjected to simple mechanical agitation~\cite{Kovach2019}. 
This suggests a reliability gap in verifying the physics of decontamination when relying on subjective manual indicators. 

\subsubsection{Safety and manual inspection limitations}
Manual inspection remains the primary mechanism for detecting residual contamination and instrument defects, yet it is among the most failure-prone stages of sterile processing.
Studies show that error rates in visual inspection are substantially higher than self-reported estimates, with visualization-dependent tasks being particularly vulnerable~\cite{nichol2024observed}.
Consequently, many inspection failures remain undetected, undermining quality assurance.

These limitations are aggravated by the increasing complexity of modern surgical instruments. 
Robotic and articulated tools have been shown to retain significantly higher residual bioburden compared to conventional instruments, even after repeated cleaning cycles~\cite{Saito2017}. 
The internal geometries of these devices exceed the effective reach of manual brushing and standard ultrasonic cleaning, exposing fundamental shortcomings in current decontamination practices. 
Many of these failures directly elevate the risk of HAIs and SSIs~\cite{garvey2023medical}.

Further, the cost of these failures is substantial, as an economic analysis showed that when SPD workflows are disrupted, the financial impact on the hospital is immediate, and this potentially costs a lot in lost surgical revenue and the possibility of outsourcing~\cite{mittenzwei2017sterile}.

\subsubsection{Sterilization challenges}
While sterilization itself is typically automated through autoclaves or chemical sterilizers, upstream preparation steps, such as packaging and loading, remain heavily dependent on human operators.
Studies have shown that improper loading practices frequently lead to wet packs and incomplete sterilization, even when downstream equipment functions correctly~\cite{meng2025optimized}.
Recent work demonstrates that classifying instrument trays based on material and thermal mass rather than just weight can significantly reduce failure rates~\cite{meng2025optimized}.
Weight-related constraints further introduce ergonomic strain and operator dissatisfaction~\cite{hao2018validation}, reinforcing the need for automation in handling and loading tasks.

\subsubsection{Workforce shortages and high turnover}
Despite serving a crucial part of a hospital, the SPD is frequently treated as a background cost center rather than a critical backbone in patient care~\cite{bush2019strategies}. 
This lack of visibility contributes to a systemic lack of respect (studies even report usages of derogatory terms) for the complexity of the work~\cite{bush2019strategies, aglugub2021exploring}, where technicians are expected to master evolving devices with often inadequate resources and training~\cite{sheffer2017roundtable}. 
Health care workers in consumer units often have a limited understanding of the work carried out by the SPD and its vital role in supporting clinical operations, seeing them as \textit{``glorified dishwashers"}, leading to consistent under-recognition of its institutional importance~\cite{bush2019strategies}. 
This results in dissatisfaction, demotivation, and reduced productivity~\cite{costa2020role}.
\textcolor{black}{The work of the SPD is physically demanding, requiring repetitive manual scrubbing, heavy lifting of instrument trays, and prolonged standing. These physically demanding tasks are well documented, and multiple studies across the board report a high prevalence of work-related musculoskeletal disorders (WMSDs) among SPD technicians worldwide~\cite{chanchai2025prevalence, williams2024work, nino2020physical, xavier2022perception}.
This physical burden contributes to high workloads, staff resignations and fatigue\cite{supare2024assess}.
The workforce often faces high pressure to prioritize speed over safety, and such conditions, in addition to staff shortages, create a culture where non-compliance can become normalized to meet the ever-increasing production targets~\cite{aglugub2021exploring}.}

\subsection{Scope and Contribution}
The use of automation and robots has increased exponentially in the past decade. 
However, as mentioned before, the work of the SPD technicians is largely manual, with some of the aspects, such as sterilization or ultrasonic cleaning, that are automated. 
There is still a huge scope for automation in the SPD, from cleaning and decontamination to transportation from sterile spaces. 
This review discusses the technologies that are currently used in the context of sterile processing, as well as covers closely related works that can be easily adapted in the SPD workflow. 
We include the main aspects of the SPD workflow: transportation, cleaning and decontamination, inspection, assembly, sterilization, and storage.
We excluded works such as applications in laparoscopy or minimally invasive procedures, as they cannot be easily adapted into the SPD workflow. 
Additionally, we limit this review to only include \textit{ex vivo} and reusable surgical instrument reprocessing. 
As far as we know, this is the first comprehensive literature review covering the state-of-the-art and trends in the usage of robots and automation in the context of sterile processing. 

The rest of this paper is organized as follows. 
In Sections~\ref{sec:cleaning}, ~\ref{sec:inspection}, and ~\ref{sec:sterilization}, we discuss the current research and advancements in robotics and automation for each of the main aspects of sterile processing. 
Section~\ref{sec:dataset} covers the relevant datasets for perception and handling of surgical instruments.
We discuss future research directions in Section~\ref{sec:direction} before we conclude in Section~\ref{sec:conclusion}.

\section{Decontamination and Cleaning}
\label{sec:cleaning}
\textcolor{black}{Given the limitations of manual cleaning and decontamination, particularly bioburden retention and ergonomic strain on SPD staff, as outlined in Section~\ref{sec:motivation}, research has increasingly focused on automating this stage through robotic handling and intelligent process control.}

To address these challenges, \textcolor{black}{recent literature has demonstrated the benefits of centralized decontamination units to ensure consistency of process and reduced residual protein contamination, in comparison to locally decontaminated instruments ~\cite{HOLMES2020443, smith2011quantitative}}. This shift is already underway in South Korea, where most large hospitals have consolidated the reprocessing of surgical and general instruments into a single central department, concentrating both volume and sterility accountability onto a comparatively small clinical team~\cite{park2023knowledge}.
In the context of endoscope reprocessing, this shift to centralization has been shown to improve oversight and standardization~\cite{Collins2021}. 
Additionally, digital automation has proven effective in addressing gaps in quality control. 
The implementation of a digital cleaning quality control module, supported by ATP bioluminescence testing, was proven to increase cleaning qualification, and at the same time, reduced instrument rewashing rates~\cite{Xiong2025}.

Physical automation has also been successfully shown to address workflow bottlenecks in the post-disinfection phase. 
The ROBERTA system integrated a compliant robotic arm into the decontamination workflow to autonomously transfer endoscopes from washer-disinfectors to storage cabinets. 
The system achieved 100\% accuracy, effectively isolating the clean side of the process from human contact and reducing the risk of recontamination during manual transfer~\cite{Allescher2022}.

Research also explored the integration of cleaning capabilities directly into the robotics workflow. 
Wagner et al.~\cite{wagner2023deep} proposed a \textcolor{black}{deep learning-based} intraoperative instrument cleaning station for a robotic scrub nurse system. 
The system uses a two-stage deep learning algorithm to autonomously decide when an instrument requires cleaning. 
Once triggered, the robot places the instrument in a cleaning station equipped with rotating brushes and a flushing mechanism. 
This approach represents a shift toward autonomous, decision-driven cleaning that could significantly reduce the bioburden accumulation. 

The effectiveness of automatic washer-disinfectors is also dependent on thermodynamic validation. 
Research adhering to ISO standards confirmed that while standard thermal disinfection cycles achieve required lethality, lower-temperature sanitization cycles often fail to meet Disinfection Assurance Levels (DAL)~\cite{Bergo2006}. 
This emphasizes the need for strictly validated automated parameters over variable manual adjustments.

When it comes to robotic automation, apart from decontaminating the surgical instruments and devices, there is a necessity for the robot itself to be clean.
The design and cleanability of robotic hardware are critical bottlenecks for safe deployment in the decontamination workflow. 
Heibeyn et al.~\cite{heibeyn2024decontamination} systematically evaluated the cleanability of a robotic gripper used for handling contaminated instruments and demonstrated that, when designed according to hygienic principles, grippers could be reliably reprocessed using standard washer-disinfector cycles even after prolonged drying times of up to 8 hours, with residual protein levels remaining below warning thresholds.
Importantly, their study showed that translational motions promote contaminant ingress and should be accessible for cleaning, whereas rotational joints are less susceptible to it, providing valuable insight into design choices to reduce contamination risks.
\textcolor{black}{Complementing this,} Lucas et al.~\cite{lucas2015evaluating} demonstrated that increasing geometric complexity, sharp bends, and inaccessible internal features contribute to the accumulation of debris that worsens over repeated cleaning cycles.
These findings clarify that robotic automation in decontamination cannot be treated as purely a handling problem.
\begin{table*}[!t]
\centering
\footnotesize
\caption{Section~\ref{sec:cleaning}: Decontamination and Cleaning Robots}
\label{tab:decon-table}
\renewcommand{\arraystretch}{1.4}
\newcolumntype{L}[1]{>{\raggedright\arraybackslash\hsize=#1\hsize}X}
\begin{tabularx}{\textwidth}{
    L{0.9} L{0.9} L{0.9} L{0.9} L{1.2} L{1.2}
}
\toprule
\textbf{Study} &
\textbf{Primary Focus} &
\textbf{Sensing Modality} &
\textbf{End-effector Actuation} &
\textbf{Validation Setting} &
\textbf{Reported Performance Metrics} \\
\midrule
ROBERTA System
(Allescher et al., 2022) \cite{Allescher2022} & 
Post-disinfection Endoscope Transfer &
Arm-based torque sensing &
Two Franka Emika Panda Arms & 
Hospital/Clinical Lab & 
Transfer accuracy from endoscope washer-disinfectors to drying/storage cabinets without manual recontamination. \\

SASHA-OR System (Wagner et al., 2023) \cite{wagner2023deep} & 
Autonomous Intraoperative Instrument Cleaning Station  &
Intel RealSense D435i depth camera + multi-stage DL pipeline  + inductive proximity sensor & 
Robot arm + 3D-printed modular container actuated via servo-spindle linear drive & 
Lab setting with imitation blood and coagulating animal tissue & 
Tip Detection mAP$_{\text{0.5}}$, Cleaning Speed, Durability \\

Heibeyn et al., 2024 \cite{heibeyn2024decontamination} & 
Cleanability + Hygienic Design of Robots & 
Quantitative residual protein assay & 
3D-printed robotic grippers & 
Laboratory with simulated (corn-starch and animal) blood & 
$\mu$g protein per instrument after 8h drying and washing\\
\bottomrule
\end{tabularx}
\end{table*}
Without explicit hygienic design constraints and validated cleanability of robot end-effectors and mechanisms, automation introduces the risk of new contamination pathways rather than eliminating existing ones. \textcolor{black}{While the research detailed above is an initial step towards robotic decontamination, cleaning and hygienic design choices, this area of research largely remains untouched, with several open-questions remaining in end-effector design and manipulation policies for instrument cleaning. Table \ref{tab:decon-table} summarizes the technologies highlighted in this section, while Section \ref{sec:future-directions-decon} highlights some potential future directions for research in this sub-domain.}
\section{Inspection and Assembly}
\label{sec:inspection}
As detailed in Section~\ref{sec:workflow}, inspection (that includes functional testing) and assembly are the next steps in the SPD workflow. 
Despite consuming the majority of labor time in the workflow, this step is largely manual with little to no automation. This manual reliance is compounded by uneven staff preparedness: in a survey of 148 central-supply and operating-room nurses across thirteen hospitals, mean reprocessing knowledge reached only 54.2\% of the maximum score, with the lowest reported percentage of correct answers in packing (44.8\%)~\cite{park2023knowledge}.
The inspection and assembly phase relies on identifying, localizing, and manipulating surgical instruments.
In the context of automation and the use of robots for inspecting, functional testing, and assembling, we subdivide the section into essential subsystems: perception and manipulation. We also identify and discuss relevant datasets in this Section. 

\subsection{Perception}
Current literature in identifying and singulating surgical instruments has largely focused on vision-based perception. 
They span from traditional RGB pipelines for barcode decoding~\cite{xu2014vision, tan2015integrated, xu2015robotic}, template matching~\cite{xu2015robotic}, and occlusion reasoning~\cite{xu2014vision, xu2015robotic, ran2023surgical}, counting~\cite{deol2024artificial} to binocular vision systems that estimate 3D poses~\cite{li2017surgical}. \textcolor{black}{Table \ref{tab:perception-table} summarizes and groups research thrusts by focus area.}
Early perception systems for surgical instruments relied on classical computer vision techniques such as contour extraction, morphological operations, and edge-based segmentation for instrument localization and classification~\cite{xu2014vision, tan2015integrated}.
More recent works increasingly adopt \textcolor{black}{deep learning-based} approaches for perception, leveraging convolutional neural networks for instrument recognition, pose estimation, and defect detection under cluttered conditions~\cite{lee2021automatic, ran2023surgical, piotrowski2024leveraging, chang2025aris, kienle2025surgical}. 
These methods enable reliable top-instrument selection and basic inspection even in cluttered environments.

Several studies explore alternatives to vision-only perception by incorporating identification technologies such as barcodes and RFID. \textcolor{black}{For instance, in the United States, under U.S. Food and Drug Administration regulations 21 CFR Part 830 and 21 CFR Part 801, reusable surgical instruments may be required to carry a Unique Device Identifier (UDI) consisting of two parts: a Device Identifier (identifying the model and labeler) and a Production Identifier (for optional data like lot number, serial number or manufacturing date). This UDI is permanently marked on the instruments in human and/or machine-readable form. Research thrusts have emphasized and demonstrated the importance of UDI codes etched on instruments, for improved instrument tracking throughout the reprocessing cycle \cite{qian2024implementing, liu2025smart}.} While barcodes offer a compact and inexpensive solution, their robustness degrades significantly in the presence of reflective surfaces and soiled instruments, which are common in real SPD workflows~\cite{xu2015robotic}. \textcolor{black}{At the time of this review article, very little research has been done towards UDI recognition, with only one research thrust applying frontier learning techniques to recognize instrument UDI text (human-readable only) \cite{yang2026lightweight}. Therefore, reading surgical instrument UDI barcodes, by overcoming noise from specular reflections and occlusions from bioburden remains an open problem.}
\textcolor{black}{In contrast, RFID-based tracking solutions allow for instrument tracking without the need for line-of-sight visualization, by securing an RFID tracker to each individual instrument.} RFID-based systems have been shown to impose lower cognitive workload while improving traceability and patient safety~\cite{kusuda2024comparison}. 
RFID has been widely studied for instrument tracking and traceability~\cite{yamashita2008identification, sawa2013shimane, hanada2015improving, yamashita2018evaluation, hendricks2022evaluation}, with demonstrated potential to reduce retained instrument incidents and support end-to-end lifecycle monitoring~\cite{yamashita2018evaluation}\textcolor{black}{, as well as tray optimization~\cite{hill2021intra, olivere2021radiofrequency}.}
 \begin{table*}[!t]
\centering
\footnotesize
\caption{Section~\ref{sec:inspection}: Perception and Identification}
\label{tab:perception-table}
\renewcommand{\arraystretch}{1.4}
\newcolumntype{L}[1]{>{\raggedright\arraybackslash\hsize=#1\hsize}X}
\begin{tabularx}{\textwidth}{
    L{0.9} L{0.9} L{0.9} L{0.9} L{1.2} L{1.2}
}
\toprule
\textbf{Study} &
\textbf{Primary Focus} &
\textbf{Sensing Modality} &
\textbf{End-effector Actuation} &
\textbf{Validation Setting} &
\textbf{Reported Performance Metrics} \\
\midrule
DeRose group (GE Global Research), 2014-15\cite{xu2014vision, tan2015integrated, xu2015robotic} & 
Instrument singulation in clutter & 
RGB camera + Classical CV techniques & 
Baxter/Adept Viper S650 Robot & 
Laboratory  & 
Instrument singulation success rate\\

Ran et al. (2023),
Deol et al. (2024),
Lee et al. (2021),
Piotrowski et al. (2024),
Kienle et al. (2025) \cite{ran2023surgical, deol2024artificial, lee2021automatic, piotrowski2024leveraging, kienle2025surgical} & 
Deep Learning Techniques for Instrument Recognition & 
CNN architectures (YOLOv7x, Faster R-CNN, Mask R-CNN, SSD, active learning) & 
N/A (Perception algorithms) & 
Laboratory / Benchtop & 
Robust localization, classification metrics (precision, recall, F1, etc.), and counting under clutter; active learning minimized data labeling overhead\\

Li et al., 2017 \cite{li2017surgical} & 
Surgical instrument sorting in clutter &
Binocular stereo vision (3D pose estimation) &
Electromagnet mounted on a UR5 Robot Arm & 
Laboratory (with limited number of distinct instrument classes) &
Instrument recognition and location picking accuracy \\

ARIS System
(Chang et al., 2025) \cite{chang2025aris} &
Automatic Instrument Recognition and Inventory & 
RGB camera + YOLOv7 trained on 2,500 hospital images (50 classes) & 
N/A (NVIDIA Xavier-NX platform) & 
Hospital & 
Number of misjudged instruments\\

Qian et al. (2024), 
Liu et al. (2025), 
Yang et al. (2026)~\cite{qian2024implementing, liu2025smart, yang2026lightweight} &
Whole-Lifecycle Instrument Tracking & 
UDI barcode detection and alignment-aware DBNet text recognition model & 
N/A (Tracking software) & 
Hospital/Laboratory & 
Measured error rates, detection metrics (Precision, recall, F1)\\

RFID Tagging Systems 
(Yamashita et al., 2008,
Sawa et al., 2013, 
Hendricks et al., 2022,
Hill, Olivere et al., 2021)~\cite{yamashita2008identification, sawa2013shimane, hendricks2022evaluation, hill2021intra, olivere2021radiofrequency} &
Non-Line-of-Sight Asset Tracking &
Ceramic RFID tags and RFID reader antennas &
N/A (Tracking hardware, infrastructure) & 
Hospital / Operating Room &
Time saved in counting instruments, tray assembly and tray optimization\\

Instrument Defect Inspection (Wang et al., 2009,
Houshmandsharifi and Bili{\c{s}}ik, 2025)~\cite{houshmandsharifi2025ensuring, wang2009machine} & 
Structural Defect Inspection in Surgical Instruments (Manufacturing defects, Sharpness, etc.) &
Classical CV techniques, CNNs &
N/A &
Laboratory &
Automated defect classification accuracy vs. manual approaches \\

Instrument Defect Inspection (Huang et al., 2025,
Campos-Montes et al., 2022,
Ain et al., 2025)  \cite{huang2025defect, campos2022implementation, ain2025real} &
Bioburden and Deterioration Inspection (blood, cracks, corrosion, etc.) & 
Supervised and Unsupervised Deep Learning &
N/A &
Laboratory &
Classification metrics (F1, P-AUROC)\\
\bottomrule
\end{tabularx}
\end{table*}

Vision-based inspection systems have also been proposed for quality assessment and defect detection. 
In~\cite{houshmandsharifi2025ensuring}, the authors demonstrate an AI-driven inspection pipeline for sternum wires using monochrome imaging, controlled illumination, and pattern matching, achieving inspection accuracy improvements from 80\% (manual) to 96\% (automated). 
Earlier works, such as~\cite{wang2009machine}, present high-precision vision systems combining CCD cameras, telecentric lenses, and sub-pixel edge detection to measure critical dimensions and surface features of surgical instruments with sub-millimeter accuracy. 

\textcolor{black}{Such vision-based inspection approaches are useful in the SPD, where damage to sharp instruments such as needles, scissors, and thumb forceps can be inspected efficiently. Detection of residual bioburden, as opposed to mechanical defects, has received comparatively little attention from a vision perspective. Recent efforts include learning-based detection of simulated contamination on instruments~\cite{huang2025unsupervised, huang2025defect} and of residues and water stains on real deteriorated instruments~\cite{campos2022implementation}, but these remain small-scale studies, and routine cleaning verification in the SPD still relies on cleaning verification tests such as ATP bioluminescence and protein assays~\cite{Xiong2025, alfa2019medical} rather than on imaging. Closing this gap is one of the directions discussed in Section~\ref{sec:sensing}.}
More recent learning-based inspection systems, such as SurgScan~\cite{ain2025real}, adopt large-scale datasets and modern object detection architectures to identify defects, including cracks, cuts, pores, scratches, and corrosion across multiple instrument types. 
These systems typically follow multi-stage pipelines involving instrument classification followed by defect localization. 

A large chunk of \textcolor{black}{vision- and learning-based perception} found in the literature used a variant of YOLO, R-CNN, or ResNet architectures. 
Active learning-based strategies have also been explored in~\cite{piotrowski2024leveraging}, where the model is trained by choosing the most informative instances to expand the training set. This minimizes labeling costs and improves data efficiency in surgical instrument perception. 
While many of these approaches have been validated in OR or laboratory settings, their underlying perception pipelines are largely transferable to SPD workflows.

Despite significant progress, perception systems for SPD automation remain fundamentally constrained by their heavy reliance on vision-based sensing. 
Purely image-based approaches are sensitive to surface reflectivity, specular highlights, occlusions, and contamination, all of which are inherent characteristics of post-operative surgical instruments. 
Subtle defects such as micro-scratches, surface abrasions, or low-contrast residue patterns often exhibit subtle visual feature differences, making reliable detection difficult even with high-resolution imaging and extensive preprocessing. 
These limitations are not artifacts of specific algorithms or datasets but arise from intrinsic constraints of optical sensing under realistic SPD conditions.

Technologies such as barcodes and RFIDs improve some of the perception challenges but introduce their own trade-offs, including infrastructure requirements, tagging costs, and limited spatial resolution for inspection tasks. 
Moreover, many existing systems rely on controlled lighting, fixed viewpoints, or instrument-specific tuning, which limits scalability across instrument sets and tray configurations. 
As a result, current perception pipelines struggle to provide the robustness, generalisability, and error recovery required for end-to-end autonomous inspection in SPD environments, suggesting the integration of complementary sensing modalities beyond vision alone.
One such modality could be the use of high-resolution tactile sensing on the robot gripper to gain additional information, possibly even identifying surface defects like scratches and defects~\cite{Yuan2017_gelsight}.
As a possible multi-modal approach for specular surfaces, vision-guided tactile poking has been proposed, in which a segmentation network first predicts safe poking regions and a high-resolution tactile sensor then recovers the local geometry that vision alone cannot resolve~\cite{jiang2022shall}.

\subsection{Manipulation}
Manipulation strategies in the literature are predominantly centered around \textcolor{black}{pick-and-place} operations for surgical instruments~\cite{tan2015integrated, xu2014vision, xu2015robotic, tan2021method, heibeyn2021design}, with some works augmenting it with impedance control~\cite{li2017surgical} or \textcolor{black}{dual-arm} coordination~\cite{wu2019coordinated} to improve safety and throughput. 
Collectively, these studies demonstrate that reliable grasping and transport of surgical instruments can be achieved using a combination of perception-driven localization, compliant manipulation techniques, and task-specific control strategies.
With respect to end effectors, the designs are numerous and sophisticated, \textcolor{black}{and salient novel designs are highlighted in Table \ref{tab:manip-table}}. \textcolor{black}{Electromagnetic grippers with passive compliance perform better in cluttered environments but only work for ferromagnetic instruments, while custom grasping mechanisms significantly improve geometric adaptability and are better suited for thin, delicate, or irregular instruments~\cite{heibeyn2021design, kim2022surggrip, agovic2010haptic}.}

\begin{figure}[htb]
    \centering
    \includegraphics[width=\columnwidth]{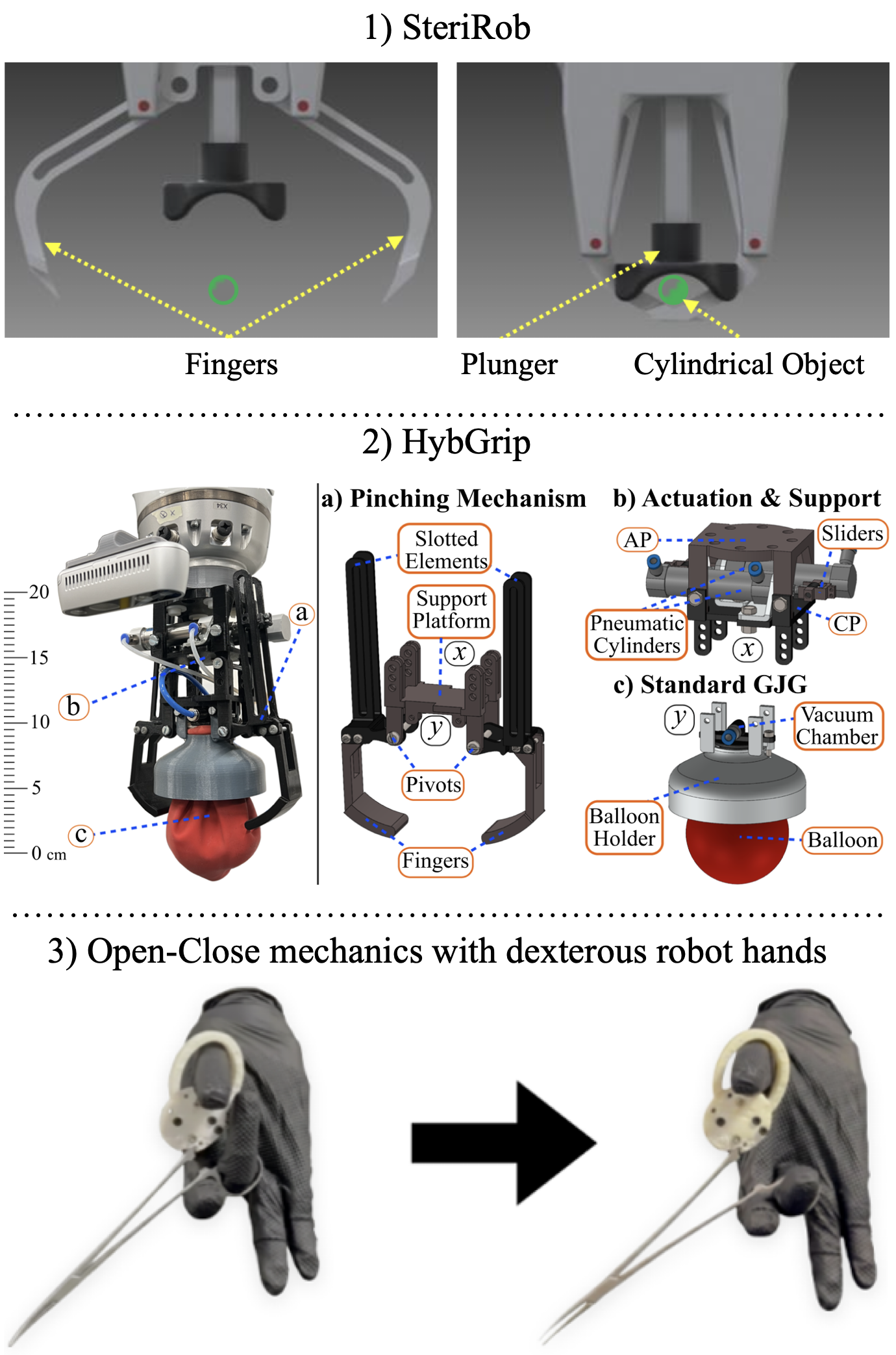}
    \caption{1) SteriRob gripper~\cite{heibeyn2021design}, 2) HybGrip and its components: \textbf{a} pinching mechanism, \textbf{b} actuation and support subsystem, and \textbf{c} standard GJG, \textbf{AP} attachment platform, \textbf{CP} central platform. \textbf{x} and \textbf{y} are coupling points~\cite{badilla2024hybgrip}, 3) Open-close mechanics of scissors with the dexterous robot hands~\cite{atar2025hand} \\\textit{(all figures, reused with permission from the authors)}}
    \label{fig:manipulators}
\end{figure}

In \cite{tan2015integrated, xu2014vision, xu2015robotic, tan2021method}, an electromagnetic gripper is integrated with the Baxter Research Robot~\cite{UMD_Baxter_Robot_2025} to retrieve surgical instruments from a cluttered environment. 
The gripper has three joints that are passive: A prismatic joint for the vertical axis, and two revolute joints for the x and y axes, with attached coil springs to make them compliant, along with a rotary damper in each revolute joint to minimize oscillations.
The system incorporates a force controller on the electromagnet with a lookup table that maps a predetermined force for each instrument, while a load cell is used to measure the contact force between the gripper and the instrument.
Rather than focusing on end-effector design, Li et al.~\cite{li2017surgical} address manipulation at the control level by proposing a robotic sorting system that relies on velocity-based motion control to execute \textcolor{black}{pick-and-place} actions.
More advanced manipulation behaviors are explored in the coordinated dual-arm framework proposed by Wu et al.~\cite{wu2019coordinated}. 
This work introduces a fuzzy hybrid control scheme to perform coordinated operations for scissor-type surgical instruments, including placing, unlocking, and stretching actions. These operations are modeled as tightly coupled dual-arm tasks subject to distinct holonomic constraints.
\begin{figure}
    \centering
    \includegraphics[width=\columnwidth]{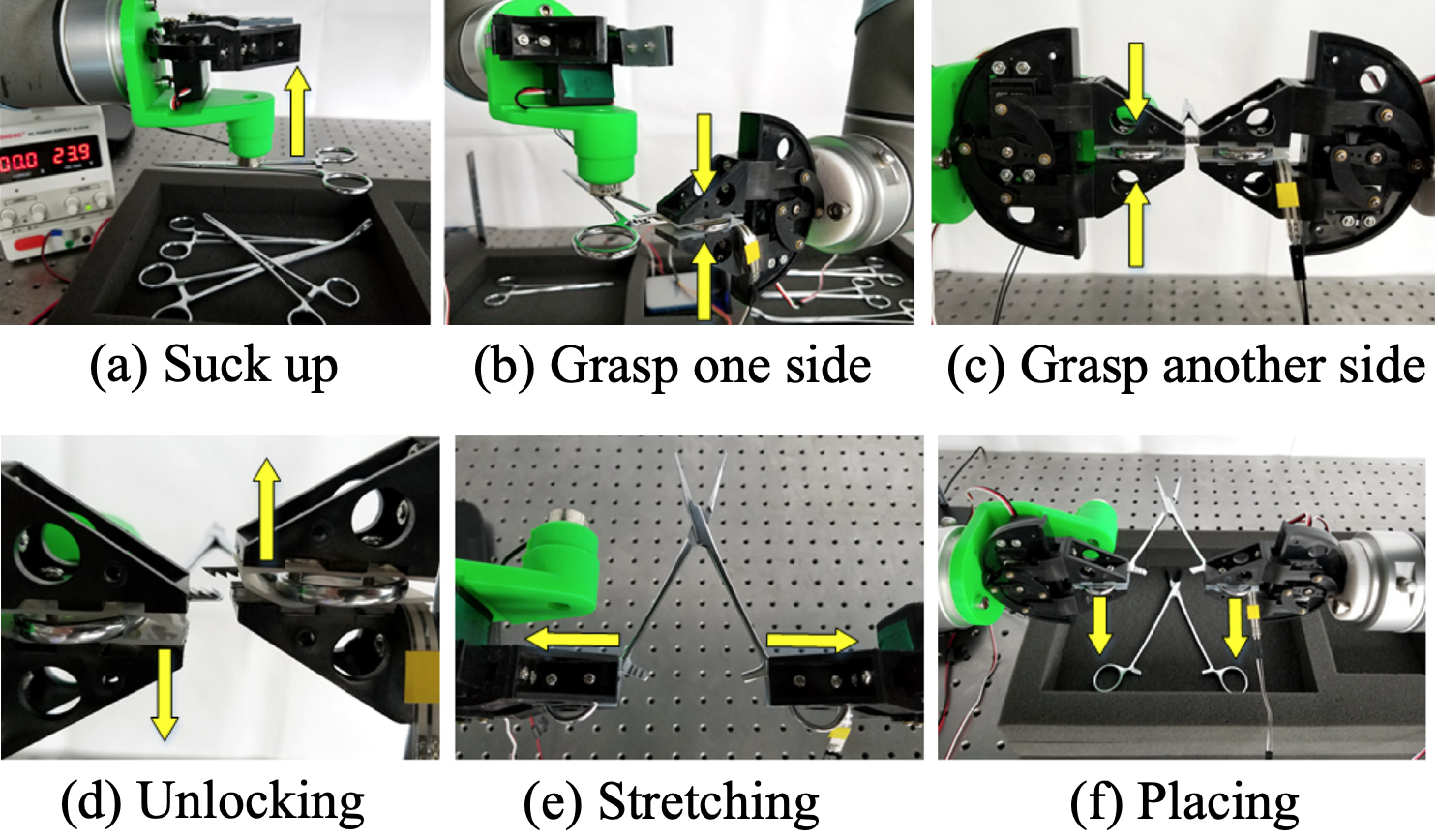}
    \caption{\textcolor{black}{Dual-arm} coordinated control sorting operation \textit{(reused with permission from the authors)}~\cite{wu2019coordinated}}
    \label{fig:dual_arm_operation}
\end{figure}
The dual-arm setup (shown in Fig.~\ref{fig:dual_arm_operation}) establishes a leader-follower architecture where the leader arm first sucks up the target instrument and hands it off to the follower, which grasps one side. 
The leader arm is equipped with a hybrid gripper that has both sucking (using an electromagnetic gripper) and grasping. 
The leader then switches to grasping by rotating the end effector joint by $\ang{90}$, and grasps the other side of the instrument. 
~\textcolor{black}{The instrument is then unlocked, stretched, and placed using a tight coordinated operation\cite{wu2019coordinated}}. 
A passive compliant gripper structure further simplifies stretching by converting a rotational opening motion into translational action. 
Beyond control strategies, significant effort has been devoted to the design of specialized end effectors for surgical instrument handling. 
SteriRob~\cite{heibeyn2021design} presents a hybrid gripper designed specifically for sterile processing applications, combining geometric adaptability with stable grasping.
SteriRob (shown in Fig.~\ref{fig:manipulators}.1) consists of two finger-like mechanisms that hug the target instrument, while a plunger subsequently applies a force on the opposite side of the instrument to hold the instrument in place, even during larger movements. 
This design supports a wide range of cylindrical instruments with diameters between 3 and 25 mm and includes wedged finger tips to accommodate thin and flat instruments.
Related hybrid designs include the gripper proposed by Badilla et al.~\cite{badilla2024hybgrip} (shown in Fig.~\ref{fig:manipulators}.2), which replaces the rigid plunging mechanism with a granular jamming-based inflatable structure~\cite{brown2010universal}.
This approach enhances adaptability to variations in object geometry and mass distribution. 
SurgGrip~\cite{kim2022surggrip} adopts a similar finger-based grasping concept using compliant mechanisms and passive springs to adjust finger length and orientation during grasping.

Another possible challenge when handling instruments is the picking from a tightly packed tray. For densely packed, mutually hooked instruments, entanglement-aware grasping has been studied outside the medical domain: a topology-based entanglement map computed from a single depth image identifies non-tangling grasp points for complex-shaped parts, outperforming earlier learning-based singulation ~\cite{Zhang2021entaglement}.
Closely related work on bent, freely curved tubes models each item as a chain of cylinders from a 3D point cloud, detects occlusions and, using force and torque feedback, determines how many items were
grasped and in which direction to rotate to resolve entanglement, which could be utilized for disentangling flexible, lumened instruments~\cite{Leao2020_tubes}.
More broadly, a recent survey of robotic perception and manipulation of deformable linear objects consolidates modelling, perception and control strategies for cables, tubes and wires, so the object class that flexible endoscopes and lumened accessories belong to, and can guide method selection for handling such items in reprocessing~\cite{caporali2026_reviewdeformable}.

Alternative approaches have also been explored for delicate surgical instruments used in microsurgical settings.
Agovic et al.~\cite{agovic2010haptic} propose a shape-conforming gripper that mimics human touch using an inflatable membrane integrated into the upper jaw of the gripper. 
The system incorporates onboard vision for coarse and fine localization and uses tactile sensing to detect incipient slip during manipulation, enabling safe handoff and placement of lightweight instruments.
More recently, Behera et al.~\cite{behera2025smart} introduce a wireless, untethered robotic system for surgical instrument retrieval that supports speech-based human robot interaction (HRI). 
Their platform integrates perception, speech recognition, and proximity sensing to enable on-demand instrument delivery in collaborative healthcare settings.
An eye-tracking–based robotic scrub nurse has been demonstrated in a simulated theatre, using theatre-wide 3D gaze localization for touchless, hands-free instrument requests~\cite{ezzat2021eyetracking}. In a first surgeon study it was rated non-inferior to a human scrub nurse and scored positively for usefulness and satisfaction on the Van der Laan acceptance scale. 

A recent work has also explored articulated instrument manipulation at the level of dexterous in-hand control. Atar et al.\cite{atar2025hand} study in-hand articulation of several tools, including surgical instruments, using a multi-fingered robotic hand (shown in Fig.~\ref{fig:manipulators}.3) with sim2real~\cite{hofer2021sim2real} and tactile force feedback, enabling stable opening and closing of instruments such as scissors and laparoscopic tools. This work highlights the complexity of contact-rich articulation while operating at a fundamentally different level of abstraction than gripper-based designs.

More recently, high-degree-of-freedom anthropomorphic hand platforms such as SharpaWave and the Wuji Hand have become available, accelerating manipulation research built upon them \cite{paliwal2026dexterous,tian2026kilohertz}. Although such research has largely centered on general-purpose or everyday manipulation, it holds potential for extension to SPD applications in which surgical instruments of diverse articulation and geometry are handled on a single platform.

The pose-estimation–based scrub nurse PERSN extends handover with instrument-orientation awareness, delivering each tool aligned to its standard grasp and autonomously returning used instruments to their designated tray position; in a study with 17 surgeons it reduced physical demand (NASA-TLX) relative to predefined-location handover~\cite{kang2026_handover}.
A large-language-model–embedded scrub-nurse system couples YOLO-based detection with occlusion reasoning and dedicated worktables for sorting and counting, illustrating how multimodal instruction following can be combined with instrument recognition for organization tasks~\cite{Ng2026_sorting}.
Vision-language-action models have also been applied to instrument handover: RoboNurse-VLA integrates a segmentation foundation model with a language model to achieve robust grasping and hand-over of surgical instruments, including previously unseen tools~\cite{li2025robonurse}.
Beyond reactive handover, a robotic scrub nurse developed at the Technical  University of Munich anticipates the next required instrument from real-time laparoscopic video, correctly predicting over 70\% of the required instruments in advance~\cite{wagner2024anticipate}. \textcolor{black}{While these approaches were developed for use in the OR, key strategies could potentially be transferred to the instrument handling tasks in sterile reprocessing.}

Despite substantial progress in robotic manipulation for surgical instrument handling, several limitations currently remain across the literature.
Existing systems primarily focus on picking and placing of instruments, while functional assessments such as ratchet verification or alignment checks are largely unaddressed. 
These are critical to the SPD workflow, where functional failures can compromise patient safety even when instruments appear visually intact.

\begin{figure}[htb]
    \centering
    \includegraphics[width=\columnwidth]{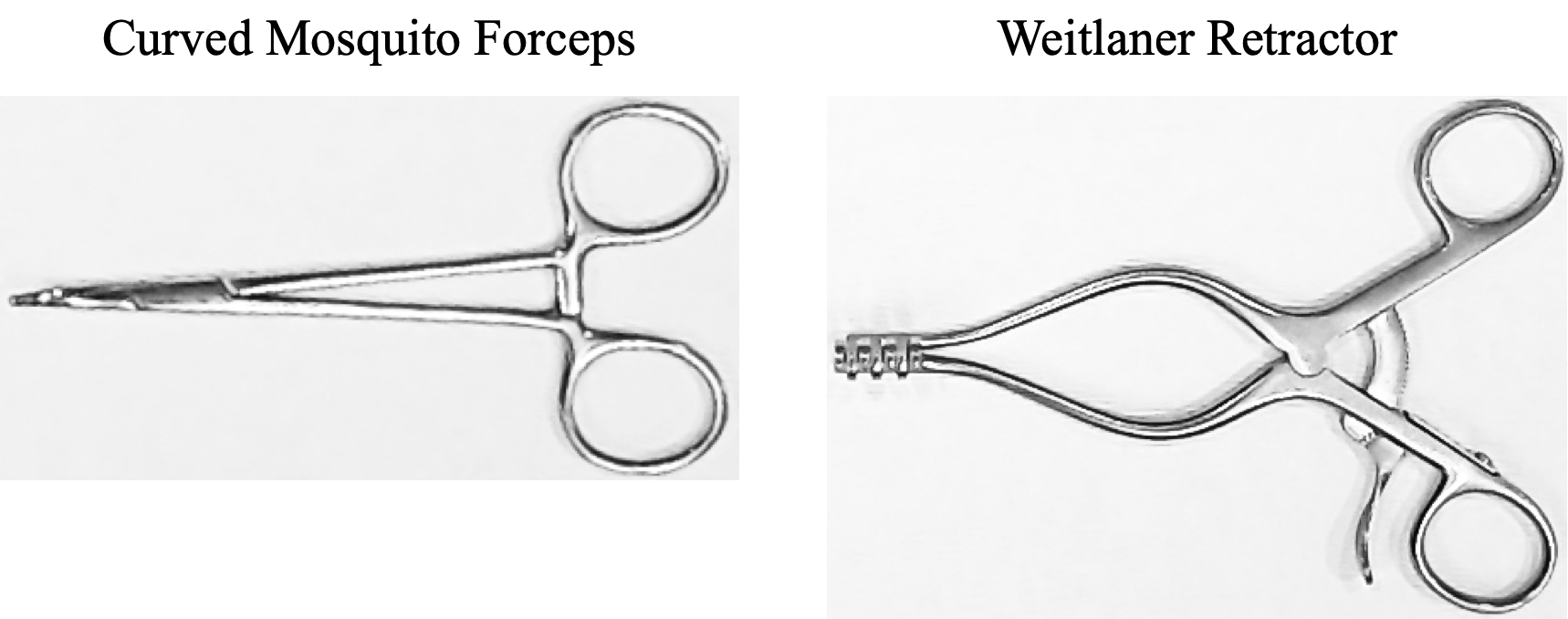}
    \caption{Example of surgical instruments having two different unlocking mechanisms}
    \label{fig:dual_arm_limit}
\end{figure}

Instrument-specific manipulation strategies remain common. 
While advanced control frameworks have demonstrated the feasibility of complex actions such as unlocking and stretching articulated instruments, these approaches are often tightly coupled to particular locking and articulation mechanisms. 
Surgical instruments exhibit substantial variability in how articulation is achieved, ranging from scissor-style ratcheted joints as in a mosquito forceps, to mechanisms with integrated press-style locking as in a Weitlaner retractor (illustrated in Fig.~\ref{fig:dual_arm_limit}), resulting in fundamentally different unlocking motions and contact requirements. 
The absence of generalized manipulation capable of accommodating this diverse set of tools limits scalability across instrument sets.
Atar et al.'s work on dexterous hand manipulation~\cite{atar2025hand}, while not developed in the context of the SPD workflows, demonstrates capabilities that could inform future approaches to handling articulation diversity.

Environmental assumptions further constrain applicability.  Learning-based grasp synthesis and error-recovery strategies have long been studied in the grasping and manipulation field, ranging from methods validated on singulated or single objects \cite{mahler2017dex, mousavian20196} to methods that generate 6-DoF grasps directly in cluttered scenes \cite{sundermeyer2021contact, breyer2021volumetric}, the latter also enabling real-time, closed-loop execution and recovery from disturbances \cite{breyer2021volumetric}. More recent work further detects 6-DoF grasps in clutter from an arbitrary single view without additional scene exploration \cite{jauhri2023learning}. However, these methods are typically validated on general household objects under controlled bench conditions, and robust operation in densely packed trays of reflective, near-identical surgical instruments, together with explicit recovery behaviors following failed grasps, slippage, or misalignment, is rarely addressed despite being routine in the real-world SPD environments.

End-effector design also presents unresolved challenges. Magnetic grippers limit their application to only ferromagnetic instruments and cannot grip non-ferromagnetic instruments made of plastics and non-magnetic alloys. This material dependence can be addressed by electroadhesion, in which a voltage applied to electrodes generates an electrostatic attractive force \cite{guo2019electroadhesion}. Because it acts on both conductive and dielectric surfaces regardless of whether the target is ferromagnetic, it can grasp heterogeneous materials, although the achievable force depends on material and contact conditions. In practice, electroadhesion has been applied to soft grippers \cite{shintake2016versatile} and to hybrid grippers that integrate an electroadhesive film with a mechanical gripper to modulate friction \cite{song2024hybrid}. Given the need for material-agnostic singulation, it is regarded as a promising direction for future application, although no application of electroadhesion directly to surgical-instrument or SPD grasping has yet been reported. Vacuum-based grippers, while effective in clean settings, fail in the presence of contamination due to clogging. 
Hybrid gripper designs overcome some of these issues, yet they are often optimized for specific geometries, most commonly cylindrical instruments, and may struggle with other shapes or large and heavy instruments where the center of mass is offset from the graspable geometry.

These gaps highlight the need for manipulation approaches that extend beyond \textcolor{black}{pick-and-place} paradigms toward function-aware and geometry-agnostic systems with recovery behaviors, evaluated under realistic sterile processing conditions.
\begin{table*}[!t]
\centering
\footnotesize
\caption{Section~\ref{sec:inspection}: Manipulator Designs for Surgical Instruments}
\label{tab:manip-table}
\renewcommand{\arraystretch}{1.4}
\newcolumntype{L}[1]{>{\raggedright\arraybackslash\hsize=#1\hsize}X}
\begin{tabularx}{\textwidth}{
    L{0.9} L{0.9} L{0.9} L{0.9} L{1.2} L{1.2}
}
\toprule
\textbf{Study} &
\textbf{Primary Focus} &
\textbf{Sensing Modality} &
\textbf{End-effector Actuation} &
\textbf{Validation Setting} &
\textbf{Reported Performance Metrics} \\
\midrule
DeRose group (GE Global Research), 2014-15\cite{xu2014vision, tan2015integrated, xu2015robotic} & 
Instrument retrieval in clutter & 
RGB camera and contact force sensing & 
3-DoF passive compliant gripper on Baxter/Adept Viper S650 Robot & 
Laboratory  & 
Success rates in instrument singulation and picking \\

Dual-arm sorting robot (Wu et al., 2019\cite{wu2019coordinated}) & 
Articulated Scissor Unlocking and Opening & 
Vision, force and position feedback & 
Dual UR5 Arms with hybrid suction (electromagnetic) and antipodal grasping fingers & 
Laboratory  & 
Times to unlock, maximum forces and unlocking depths \\

SteriRob (Heibeyn et al., 2021 \cite{heibeyn2021design}) &
Adaptable Instrument Gripper & 
Position / force sensors & 
Two antipodal fingers + active force plunger & 
Laboratory & 
Instrument types, Precision, Force/Torque Absorption, Grasp Robustness, Grip position flexibility\\

HybGrip (Badilla-Solorzano et al., 2024 \cite{badilla2024hybgrip}) &
Multi-modal hybrid gripping mechanism & 
RGB-D vision + pressure feedback & 
Mechanical pinching mechanism + granular jamming inflatable balloon & 
Laboratory & 
Picking success rate, holding force\\

SurgGrip (Kim et al., 2022 \cite{kim2022surggrip}) &
Grasping variable thickness instruments & 
Vision-based guidance, load and position tracking & 
Compliant 3D-printed finger gripper with passive springs and soft finger pads & 
Laboratory & 
Grasping success rates, grasping speed, grasping forces\\

Behera et al., 2025 \cite{behera2025smart} &
Voice command based instrument retrieval &
Speech recognition + proximity sensing + vision &
Wireless custom gripper with camera, proximity sensors and antipodal grasping jaws & 
Laboratory &
Object detection, speech recognition, and proximity sensor accuracy \\

Atar et al., 2025 \cite{atar2025hand} & 
In-Hand Tool Articulation & 
Tactile sensing pads & 
Multi-fingered anthropomorphic robotic hand & 
Laboratory &
Opening displacement, closing residual, perturbation analysis\\
\bottomrule
\end{tabularx}
\end{table*}
\subsection{Datasets}
\label{sec:dataset}
As mentioned earlier, the predominant perception method used in literature for detecting surgical instruments is vision. 
The majority of vision-based perception we found in the literature are for \textit{in vivo} medical applications~\cite{kong_accurate_2021, yamazaki_automated_2020, cho_automatic_2021, shen_branch_2023, grammatikopoulou_cadis_2021, lee_davincigan_nodate, lam_deep_2022, ahmed_deep_2024, bouget_detecting_2015, lee_evaluation_2020, baby_forks_2023, sr_konduri_full_2024, wang_generalizing_2023, de_bruijne_medical_2021, kletz_identifying_2019, liu_instrumentnet_2023, martel_medical_2020, lokoc_multimedia_2021, kitaguchi_limited_2022, wang_object_2021, rieke_realtime_2016, wang_medical_2022, han_robust_mips_2025, wei_segmatch_2025, azqueta_gavaldon_segmentation_2020, cardoso_interpretable_2020, xu_spine_2025, colleoni_ssis_seg_2022, qin_surgical_2019, lotfi_surgical_2020, choi_surgical_tools_2017, streckert_using_2023}. 
The datasets used in these works may not be suitable for the SPD environments.  
The field is still dominated by intraoperative endoscopic/robotic surgery, which is good for tool presence, segmentation \textit{in vivo}, and is often not suitable for tabletop clutter, reflective instruments, occlusions from piles, and fine-grained differentiation of near-identical instruments, which are common scenarios in the SPD workflow.
In the context of automation in SPD, datasets should ideally support tabletop/tray/bin scenes, fine-grained instrument classes that include occluded or partial views, dense spatial annotations which are needed for manipulation, such as instance segmentation, orientations, keypoints, and/or 6D poses with tool groups and classes, nuisance factors such as specular highlights, bio burden and liquid residue (for inspection), occlusions, mixed backgrounds, and inconsistent lighting, generalisability across hospitals and departments.
Reliable perception and manipulation of surgical instruments in SPD critically depend on these factors and the availability of representative and well-annotated datasets that describe these factors. 

\textit{Ex vivo} datasets that are applicable in SPD scenarios include curated photos of instruments laid out on surfaces with accompanying annotations such as bounding boxes, segmentation masks, and class labels. 
Additional modalities such as depth, point cloud, thermal sensing, and multi-view would be beneficial. 
When it comes to inspection and fault detection in surgical instruments, there are a handful of datasets available. 
Huang et al.~\cite{huang2025unsupervised, huang2025defect} contributed a custom-built dataset of images shot inside a light box using an iPhone 16 Pro. 
The dataset consists of 20 classes with 4 defect-free samples per class. 
Food coloring was applied to the instruments to simulate contamination. 
They collected 15 sample images spanning five of the 20 classes representing defective samples. 
The annotations consist of ground truth labels for instruments as well as bounding boxes and segmentation masks for the defective areas.
Campos et al.~\cite{campos2022implementation} collected 1097 images of surgical instruments, consisting of seven instrument classes.
Unlike ~\cite{huang2025unsupervised}, a total of 860 images of real deteriorated instruments, categorized into six failure types (Cracks, Silicate, Corrosion, Residues, Water Stains, and Stings), were also collected from real instruments. 
The dataset consists of bounding box annotations for both the instrument type as well as the failure spots. 

\begin{figure}[htb]
    \centering
    \includegraphics[width=\columnwidth]{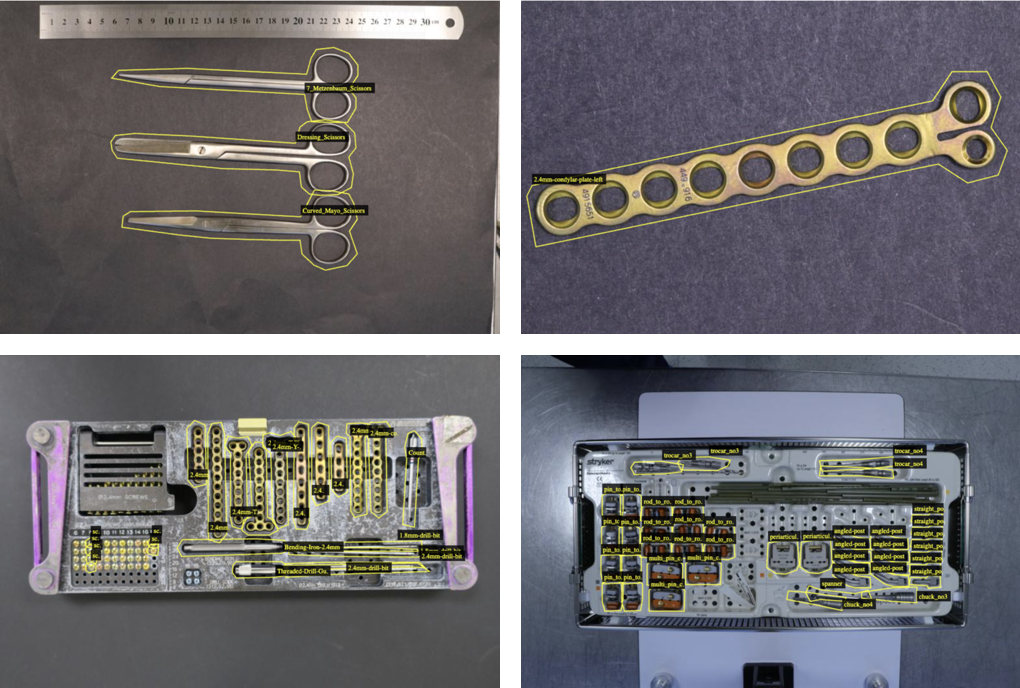}
    \caption{HOSPI-Tools dataset, showing a few instances with polygon annotations}
    \label{fig:hospitools}
\end{figure}

There are several datasets available for the detection and localization of \textit{ex vivo} surgical instruments. 
In the context of SPD, these can be useful in automating organization and tray assembly tasks. 
These are largely RGB image datasets with task-specific annotations. The work of Song et al.~\cite{song2022fast} is the only work that attempts to build a data collection apparatus for large-scale dataset collection with a view towards future manipulation tasks. 
Chang et al.~\cite{chang2025aris} collected a total of 2500 images of orthopedic surgical instruments with 50 different classes for their ARIS system in a hospital environment. Many images in this dataset contain multiple instruments in frame, with and without overlaps.
They annotate the images with bounding boxes and class labels, and benchmark the dataset using the YOLOv7 architecture~\cite{wang2023yolov7}.
The SID-RAS dataset~\cite{chellamani2025robust} consists of 6000 high-resolution images with nine instrument categories, collected under controlled settings and annotated for detection. 
It includes augmentations such as blur, lighting shifts, simulated blood stains, and rotations, and includes overlapping subsets. 
The dataset was benchmarked on six variants of YOLO models.
The SID19~\cite{hou2022adaptive}, on the other hand, consists of 19 different surgical instruments and a total of 3800 images with one object per image. 
Their dataset consists of instrument images with different states (open, closed) and viewpoints. 
The instruments are sourced from particular surgical instrument kits of the three common surgeries (appendectomy, cholecystectomy, and cesarean section), and are shot on a black background. 
As the intended task was classification, they only have class label annotations for the images.
One of the largest datasets in literature is the HOSPI-Tools dataset~\cite{rodrigues2022evaluation}, consisting of 15,522 images (there is also a version of the dataset with 40,000 images~\cite{rodrigues2022surgical}) of 360 surgical instruments from orthopaedic and general surgery. 
The dataset is organized hierarchically and contains class labels, bounding boxes, and mask annotations.
Fig.~\ref{fig:hospitools} shows examples of instruments and the annotations from the dataset.

\begin{figure}[htb]
    \centering
    \includegraphics[width=0.9\columnwidth]{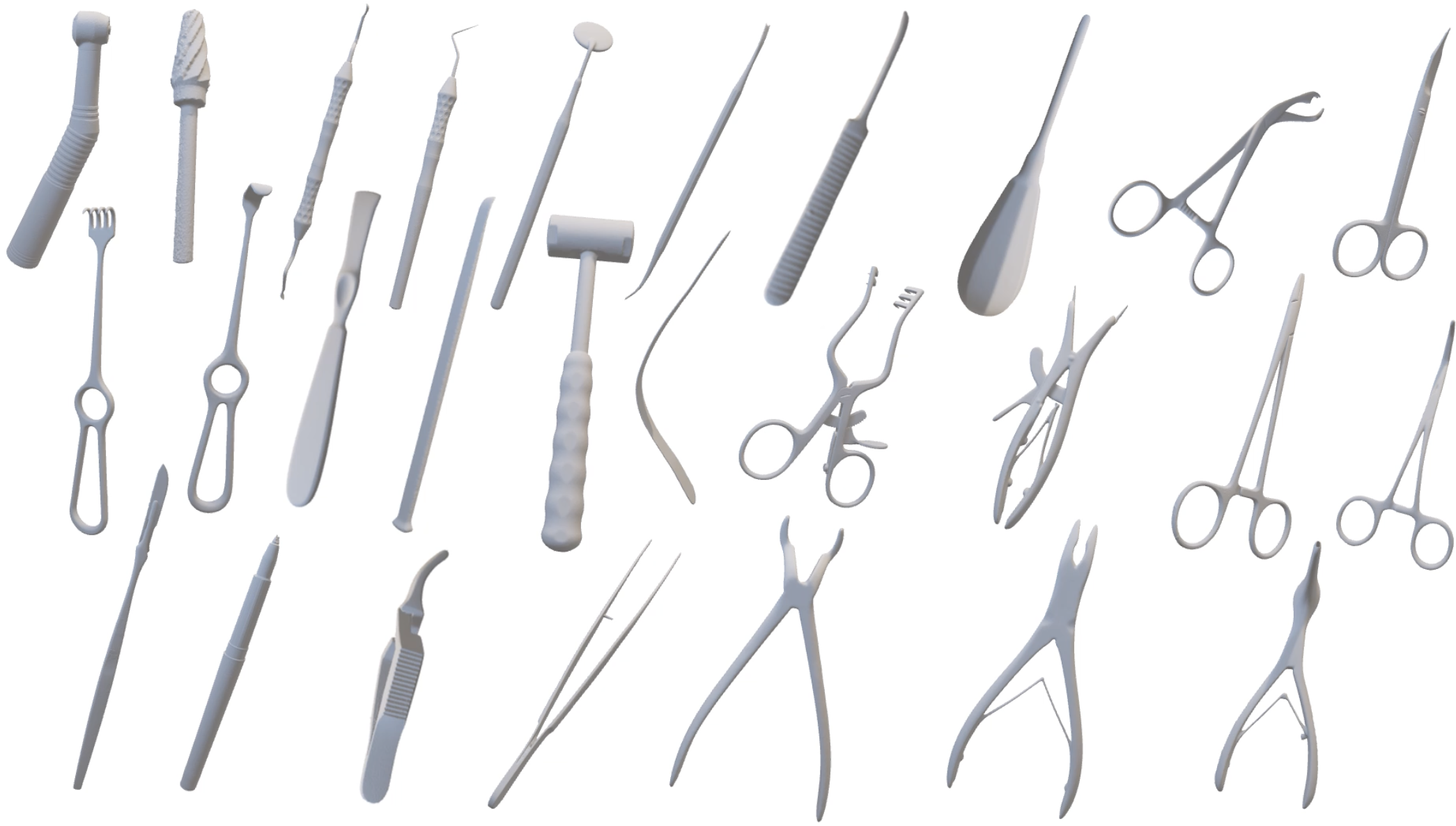}
    \caption{3D-COSI dataset example~\cite{luijten20233d}. \textit{(Frame used from the video shared as part of the dataset by authors)}}
    \label{fig:synthetic_data}
\end{figure}

Beyond real-world imagery, synthetic datasets such as 3D-COSI~\cite{luijten20233d} and the dataset of Wiese et al.~\cite{wiese2025detection} provide detailed 3D mesh models of surgical instruments, enabling controlled rendering and systematic evaluation of perception and pose estimation methods.
Fig.~\ref{fig:synthetic_data} shows various 3D meshes from the 3D-COSI dataset.
Advantages of synthetic datasets are that they can be automatically annotated, eliminating the need for a manual and labor-intensive annotation process, and they make it easier to generate huge dataset samples with multiple views or multimodal data, such as RGB with depth information. These datasets are useful in pre-training models, which can later be finetuned with real-world data using techniques such as transfer learning.

Other useful datasets for recognition include the de novo dataset~\cite{deol2024artificial}, consisting of 13,213 tool instances (over 1004 images, both overlapping and non-overlapping) and 11 classes with bounding box annotations, the wisdom teeth extraction dataset from~\cite{badilla2022deep} with 18 classes and 369 total RGB-D images with bounding box annotations and extracted segmentation masks, the dataset from~\cite{lehr2023image} consisting of over 6500 images and 156 instruments with class labels per image, the dataset from~\cite{jiang2023surgical} with 2977 instances (over 740 images, both overlapping and non-overlapping) and eight classes with bounding box annotations, \cite{atabuzzaman2025real} collected 4749 multi-view image pairs consisting of 95 categories of surgical instruments for ultra-fine-grained classification. Table~\ref{tab:spd_datasets} summarizes these datasets for quick reference. It also states the availability of these datasets (\cmark denotes publicly available, and \textbf{\textemdash} denotes no information).

Apart from the above-mentioned datasets, there are numerous databases for sourcing datasets. These include 
\href{https://www.kaggle.com/}{Kaggle}, 
\href{https://universe.roboflow.com/}{Roboflow Universe},
\href{https://data.mendeley.com/}{Mendeley Data},
\href{https://zenodo.org/}{zenodo}, and
\href{https://datasetninja.com/}{Dataset Ninja}.
There are several publicly available and relevant datasets available to researchers from these sources.

\begin{sidewaystable*}[p]
\centering
\footnotesize 
\caption{Summary of relevant and notable datasets}
\label{tab:spd_datasets}
\renewcommand{\arraystretch}{2}
\begin{tabular}{
    p{3cm}
    p{3cm}
    p{3.1cm}
    p{3.1cm}
    p{4cm}
    p{4cm}
    C{1.2cm}
}
\toprule
\multicolumn{1}{c}{\textbf{Dataset}} &
\multicolumn{1}{c}{\textbf{Domain / Scene}} &
\multicolumn{1}{c}{\textbf{Size}} &
\multicolumn{1}{c}{\textbf{Intended Use Case}} &
\multicolumn{1}{c}{\textbf{Data Collection}} &
\multicolumn{1}{c}{\textbf{Annotations}} &
\multicolumn{1}{c}{\textbf{Public}} \\
\midrule
HOSPI-Tools~\cite{rodrigues2022evaluation} &
Controlled hospital capture &
15,522 images; 360 classes &
Hierarchical tool recognition, classification, and semantic segmentation &
On-site DSLR photos; varied backgrounds; mixed illumination &
Bounding boxes with class labels; segmentation masks &
\cmark \\

SID-RAS\cite{chellamani2025robust} &
Benchtop &
6000 images; 9 classes &
Detection and localization under visual nuisance &
Smartphone images with augmentation; simulated blood stains; overlapping subsets &
Bounding boxes with class labels &
\cmark \\

Atabuzzaman et al.~\cite{atabuzzaman2025real} &
Controlled imaging platform &
4749 image-pairs, 95 classes &
Fine-grained classification &
Multi-view image pairs &
Class labels &
\cmark \\

Lavado~\cite{dilavado2020labeled} &
Benchtop, inside tray &
3009 images; 4 classes &
Detection, localization, and occlusion (top or bottom) &
Images of different tools, including overlapping instruments &
Bounding boxes; class labels; top / bottom occlusion &
\cmark \\

Badilla et al.~\cite{badilla2022deep} &
Wisdom teeth extraction kit &
369 images, 18 classes &
Detection and segmentation &
RGB-D images &
Bounding boxes with labels; segmentation masks &
\cmark \\

3D-COSI~\cite{luijten20233d} &
3D scanned models &
103 instruments; 234 STL files &
Detection, tracking, synthetic data generation &
Structured-light 3D scanning &
Full 3D geometry + metadata &
\cmark \\

De novo~\cite{deol2024artificial} &
Benchtop experimental setup &
1004 images; 13,213 instances; 11 classes &
Detection; counting &
Overlapping and non-overlapping instances &
Bounding boxes with class labels &
On request \\
SurgScan~\cite{ain2025real} &
Frequently exported surgical instruments &
8573 images (102,876 augmented); 11 tool types; 5 defect types &
Defect classification &
Images of real-world defects on surgical instruments &
Class labels &
\textbf{\textemdash} \\

Lehr et al.~\cite{lehr2023image} &
Controlled setup &
6500 images; 156 classes &
Fine-grained classification &
Images of isolated tools &
Class labels &
\textbf{\textemdash} \\

SID19\cite{hou2022adaptive} &
Single instrument on black background &
3800 images; 19 classes &
Instrument classification &
Different tool states (open / close) and view points; black background &
Class labels &
\textbf{\textemdash} \\

Chang et al.~\cite{chang2025aris} &
Orthopedic instruments &
2500 images, 50 classes &
Automatic recognition and inventory system &
Overlapping and non-overlapping instances &
Bounding boxes with labels &
\textbf{\textemdash} \\

Campos et al.~\cite{campos2022implementation} &
Real instrument failures &
1097 images for detection; 860 samples of deteriorated instruments; 6 failure types; 7 tool classes &
detect deterioration and failure &
Full view and close-up of tools and failure spots &
Bounding boxes with labels of tools and failure spots &
\textbf{\textemdash} \\

Jiang et al.~\cite{jiang2023surgical} &
Benchtop on surgical drapes &
740 images; 8 classes &
Detection and counting &
Overlapping and non-overlapping instances &
Bounding boxes with class labels &
\textbf{\textemdash} \\

Haider et al.~\cite{haider2025use} &
Clinical instrument photography &
92 images; 25 instruments &
Instrument recognition (multimodal) &
Smartphone images, multiple viewpoints &
Image-level category and subtype labels &
\textbf{\textemdash} \\

Huang et al.~\cite{huang2025unsupervised} &
Controlled Imaging inside a light box &
80 defect-free and 15 defective samples; 20 classes &
Contamination detection &
Simulated contamination using food coloring; smartphone images &
Class labels; contamination masks &
\textbf{\textemdash} \\
\bottomrule
\end{tabular}
\end{sidewaystable*}

\section{Sterilization, Storage and Transportation}
\label{sec:sterilization}
In this Section, we will review research that has investigated any form of robotics and automation towards the destruction of bioburden on inanimate surfaces, whether in the form of biological matter or pathogenic deposition on surfaces (\textcolor{black}{summarized in Table \ref{tab:steri-table}}). While the previous sections focused mostly on individual instruments, these downstream phases operate at the tray level and are important for maintaining the chain of sterility until the tray is used in the OR.

\subsection{Sterilization Process Automation}
Robotics and automation in the context of sterilization and disinfection have overwhelmingly focused on disinfecting surfaces within hospital rooms or intensive care units (discussed further in Section~\ref{subsec:env-cleaning}). 
Particularly after the onset of the COVID-19 pandemic, robotics research groups quickly responded with unique solutions towards surface disinfection using robots~\cite{yang2020combating, gao2021progress}. 

To further remove human error from the verification loop, the Internet of Things (IoT) has been applied to monitor sterilization parameters. An IoT-based architecture was proposed in~\cite{hung2020using}, where high-temperature pressure sensors are embedded directly into instrument trays. This system logs temperature and pressure curves and automatically validates that sterilization standards are met and manages expiration dates.

\subsection{Automated Storage and Handling}
After sterilization, trays must be moved to storage without compromising their sterile status. 
The logistics performed on the clean side of the SPD (the area after disinfection where sterile instruments are handled) is highly susceptible to recontamination and human error. Manual handling poses a risk of recontamination or physical damage to the sterile covering. 
To address this risk, a collaborative robot framework was designed~\cite{voigt2025introducing} specifically for the post-sterilization phase. 
This system uses a dual-arm setup with a unit to autonomously extract endoscope baskets from washers and transport them to drying and storage cabinets. 
In this study, the robots are used to autonomously transport an endoscope basket from an automated reprocessing unit to a storage cabinet. 
To ensure the sterility of the equipment, the robot performs a direct handover, which prevents the risk of contamination by its surrounding environment.

\subsection{Transportation}
The transportation of surgical trays between the SPD and the OR is a logistical challenge that requires considerable human labor. 
Mobile manipulators have been proposed to automate this delivery within the hospital. 
In~\cite{tan2016integrated}, the authors developed an integrated robotic system that combines a mobile base with a vision-guided manipulator. 
Their system used a self-aligning end-effector to tackle navigation errors, and this enabled the robot to autonomously connect to case carts and pick up instrument trays for transportation. 
Similarly, in~\cite{kosa2023robots}, the economic viability of carrier robots was highlighted in hospital settings. 
The analysis suggests that while robots are still developing in this area, infrastructure support robots for logistics are at a high technology readiness level~\cite{aydinocak2023robotics}. 
These \textcolor{black}{autonomous mobile robots (AMRs)} can navigate hospital environments to deliver items, with platforms such as Moxi (Diligent Robots, Austin, TX, USA) already being used in clinical settings to help with manual delivery tasks~\cite{diligent_moxi}. 
Moxi further provides a case study in the application of HRI for transport robots. 
It integrates social intelligence features, such as an expressive face and acoustic signals, to facilitate acceptance and collaborate with nursing staff~\cite{diligent_moxi, aydinocak2023robotics}. Commercial AMRs specialized for CSSD transport have also emerged. For example, Yujin Robot's GoCart200 Omni is certified to an IP X5 waterproof rating for CSSD applications and, integrated with a fleet management system (FMS), has been reported to automate the in-hospital transport within the surgical-instrument sterilization workflow \cite{yujin_gocart200omni}.

\subsection{Robotics and Automation for Environmental Cleaning}
\label{subsec:env-cleaning}
Disinfection involves the mechanical, chemical or optical removal of pathogens from an environment. 
\textcolor{black}{Traditionally, mechanical and chemical disinfection are applied for thorough cleaning in SPD, while ultraviolet~(UV) light is limited to contactless disinfection of surfaces, which lends itself well to robotic approaches.} 
Among chemical disinfection, Zhao et al.~\cite{zhao2021smart} developed a mobile robot equipped with a chlorine dioxide spraying system that uses RRT-Connect to traverse between predefined waypoints and disinfect \textit{E. coli} petri dishes placed around a hospital room. 
The system utilizes a manipulatable nozzle to disperse chlorine dioxide ($ClO_2$) for environmental disinfection. 
Similar systems substituting the chemical agent with hydrogen peroxide ($H_2O_2$) have demonstrated significant success in eliminating airborne bacteria and fungi from hospital, commercial, and domestic settings \cite{ruan2021smart}. 
While traditional chemical spraying systems don't rely on any infection-based models for navigation, a novel approach by Chio et al.~\cite{chio2022design} employs a dynamic disinfection model using particulate matter sensors as a basis for navigation.
Several research groups responded to the pandemic by developing and deploying UV-based surface disinfection robots, summarized thoroughly in literature~\cite{pfleger2025uv, mehta2023uv, pandya2023ultraviolet}. 
For instance, authors in~\cite{pierson2021designing} presented the design and rapid deployment of a mobile UVC robot capable of neutralizing 99\% of coronaviruses in large shared spaces. 
To address the critical challenge of operating UV robots safely around humans, RoboCoV was proposed~\cite{bratu2024robocov}. 
It is an autonomous platform that performs a dual-safety system that combines passive infrared (PIR) sensors with computer vision-based human detection to instantly deactivate radiation when detecting human presence. Efforts to combine UV disinfection with physical wiping have also emerged. Byun et al. \cite{byun2025autonomous} developed an autonomous robot that couples robot-arm surface wiping with targeted UV-C irradiation and evaluated it in a real hospital environment, demonstrating that contact-based mechanical wiping and contactless UV disinfection can be combined complementarily; this physical-wiping-based approach could be extended to decontamination and clean-side environmental management in the SPD. In addition, robots that autonomously recognize disinfection targets and perform selective, targeted disinfection have been introduced for hospital-environment disinfection \cite{lim2024recent}.
\begin{table*}[!t]
\centering
\footnotesize
\caption{Section~\ref{sec:sterilization}: Sterilization, Transportation and Disinfection Robots}
\label{tab:steri-table}
\renewcommand{\arraystretch}{1.4}
\newcolumntype{L}[1]{>{\raggedright\arraybackslash\hsize=#1\hsize}X}
\begin{tabularx}{\textwidth}{
    L{0.9} L{0.9} L{0.9} L{0.9} L{1.2} L{1.2}
}
\toprule
\textbf{Study} &
\textbf{Primary Focus} &
\textbf{Sensing Modality} &
\textbf{End-effector Actuation} &
\textbf{Validation Setting} &
\textbf{Reported Performance Metrics} \\
\midrule
Voigt et al.~\cite{voigt2025introducing} & 
Post-Sterilization Storage and Handling & 
Vision and robot position, forces & 
Dual-arm collaborative robot system & 
Laboratory  & 
Anomalous contact forces, trial success, time taken \\

Tan et al.~\cite{tan2016integrated} &
Tray transport within SPD &
Vision & 
Powerbot mobile robot and Schunk 6-DOF robot arm with custom grasper &
Laboratory &
Grasping success rate\\

Disinfection Robots: Chemical Spraying~\cite{zhao2021smart, ruan2021smart} &
Liquid and Aerosol Spray Dispensing Robots &
Particulate matter sensors + mobile navigation sensors & 
Mobile Robot platforms with Nozzles to spray $ClO_2$ or $H_2O_2$ &
Laboratory, Hospital, Office scenarios &
Disinfection success rates (in petri dish)\\

Disinfection Robots: UV-C Radiation~\cite{pierson2021designing, bratu2024robocov}&
UV-C Radiation Robots &
LiDAR, PIR sensors, vision & 
Mobile UV-C radiation lamp array / emitter platform &
Hospital / Food Bank / Shared Clinical Spaces / Laboratory &
Dosage delivery (in mJ/cm$^2$), time to complete dosage, human detection\\

Disinfection Robots: Wiping + UV-C~\cite{byun2025autonomous} & 
Hybrid UV-C Radiation and Mechanical Wiping &
Lidar, F/T sensor, RGB-D Camera & 
Mobile platform with UV-C, Robot Arm with custom wiping tool &
Hospital &
ATP values, absorbed energy, time taken, normal forces applied, cost effectiveness\\
\bottomrule
\end{tabularx}
\end{table*}
\section{Future Research Directions}
\label{sec:direction}
While individual components of the SPD workflow have seen isolated automation efforts, considerable research gaps remain, preventing a fully autonomous sterile processing loop. 
Based on the current research trends and limitations identified in the literature, we propose the following directions for future research.

\subsection{End-to-End SPD integration}
To the best of our knowledge, only the work by Sankaranarayanan et al. \cite{sankaranarayanan2026towards} and Song et al. \cite{song2022fast} attempts large-scale SPD pipelines. Most current solutions are divided, and they only address either transport or specific tasks like washer loading in isolation~\cite{Allescher2022}. Future research must focus on the orchestration of these disparate systems. The Service-Oriented Architecture (SOA) proposed for tracking information flow~\cite{ma2012service} needs to be extended to physical robotic control, which enables the system for continuous handovers between decontamination robots, mobile transport units, and assembly systems. Research in dynamic scheduling algorithms that can handle the process of surgical volume and tray requirements are needed, as static planning models have been shown to fail in the SPD environment~\cite{islam2024navigating}.
Track and trace systems for surgical instruments are in high demand in hospitals~\cite{ishiyama2023automated}. Successful research in this area can help with automatic inventory management, which saves costs, time, and workload of the technicians.

\subsection{Sensing} \label{sec:sensing}
Current automation pipelines mostly depend on open-loop execution or subjective human visual inspection, which has been proven unreliable for detecting small bioburden~\cite{alfa2019medical, nichol2024observed}. 
There is a need for robotic systems integrated with advanced sensory systems that go further than common computer vision methods. 
Research should study the integration of real-time biochemical sensors into robotic end-effectors to detect organic residuals on complex instruments before they are transferred to the clean side~\cite{alfa2019medical}. 
Additionally, replacing chemical indicators with real-time monitoring of cavitation energy is necessary to validate the physics of cleaning dynamically~\cite{Kovach2019}.

\subsection{Dataset}
There is an abundance in vision-based sensing of surgical instruments; as a result, a large number of datasets are available as discussed in Section~\ref{sec:dataset}. 
However, we could not find datasets for other important SPD tasks, such as instrument material detection. 
Surgical instruments can be made of different materials, including stainless steel, titanium, or even plastics and rubber. 
\textcolor{black}{Having reliable multimodal datasets can be beneficial for material classification, and future research directions can take inspiration from large-scale in-the-wild multi-modal haptic datasets such as CLAMP, adapting data collection methodologies to surgical instruments \cite{thakkar2025clamp}.}
Due to the advancements in computing and hardware, sim2real~\cite{hofer2021sim2real} is a commonly used technique for training models using synthetic data that can be deployed into the real world. 
There are only a handful of datasets that offer instrument meshes, such as~\cite{luijten20233d, wiese2025detection}. 
Research needs to be expanded in this area as this will pave the way in the future for interesting reinforcement learning-based approaches for solving advanced instrument handling and manipulation.
Synthetic datasets also eliminate the tedious manual annotation process, simplifying the training process.
We also realized that there is a void in dataset availability for the inspection of instruments. 
These include datasets of defective instruments, soiled instruments with debris, and bioburden. 

\subsection{Inspection}
Inspection is one of the most time-consuming and cumbersome tasks in the SPD workflow. 
Each instrument, after cleaning, needs to be precisely inspected for any leftover contamination and corrosion before functional testing. \textcolor{black}{Few works in the literature have directly addressed learning-based approaches for inspecting surgical instruments~\cite{huang2025defect}. Robotics can help with this effort, particularly for minimally invasive instruments and robotic instruments. Recent work has shown the value of using borescopes for inspecting the lumens of minimally invasive instruments~\cite{zhan2025utility, ofstead2020sterilization}, and utilizing miniature continuum robots for instrument inspection may be another exciting avenue for future research along these lines.}

\subsection{Tray Assembly}
While prior works have addressed related subtasks such as instrument sorting or binning within trays~\cite{tan2015integrated, wu2019coordinated} and the decluttering of surgical instruments~\cite{xu2014vision, li2017surgical}, these studies do not consider the problem of end-to-end surgical instrument tray assembly. 
To our knowledge, only the work of Sankaranarayanan et al.~\cite{sankaranarayanan2026towards} explicitly focuses on autonomous tray assembly, with an emphasis on space-efficient placement and collision-aware organization of instruments. Tray assembly is one of the crucial parts of the SPD workflow. An efficiently assembled tray minimizes instrument collisions, thereby increasing instrument longevity and potentially reducing instrument replacement costs. A well-assembled tray also minimizes displacements within the tray, reduces clutter, and saves precious time in the OR while also reducing the workload of the OR nurses. 
\textcolor{black}{Therefore, research into robotic tray assembly is an underexplored, yet much needed open research problem. Here, future research directions can look to category-level manipulation policies such as kPAM, which are robust to variations between objects within a category, and have demonstrated success in tasks like hanging coffee mugs on a rack by their handles \cite{manuelli2019kpam, gao2021kpam}. These category-level tasks are similar to hanging surgical instruments on stringers and may prove to be robust to the large variability between instruments.}

\textcolor{black}{Fundamentally, surgical tray assembly is a classic bin packing problem, where articulated rigid bodies are to be categorized and placed within a bin to maximize bin utilization, while minimizing contact-induced damage between instruments. When viewed through this lens, a number of recent multimodal property-aware bin-packing policies for non-rigid, soft and fragile bodies can be readily adapted and explored for the robotic tray assembly problem \cite{pan2026opa, chen2024real, santos2024learning}.}

\subsection{Human Robot Interaction (HRI)}
Since musculoskeletal disorders are common among SPD staff due to heavy lifting and repetitive motions~\cite{chanchai2025prevalence}, research should prioritize collaborative robots (cobots) that can offload these specific physical burdens. Rather than full replacement, research into ergonomic HRI solutions, such as exoskeletons for lifting instrument trays, could potentially reduce injury rates and staff turnovers significantly, while keeping the human expert in the loop for complex decision-making~\cite{bush2019strategies}. \textcolor{black}{Robots can also serve important roles in training SPD technicians. Cao et al. explored the utilization of a robotic crash cart in providing real-time training feedback, personalization, and learning assistance with training healthcare workers~\cite{cao2026robot}. Similarly, robots like ASTRID~\cite{qian2025astrid}, were used for sterile technique training. Such robots, as learning assistants adapted to SPD-staff training, could prove to be very useful in resource strained SPDs, where staff shortages and high churn rates require constantly training incoming technicians. Similarly, future studies in HRI could also evaluate usability, acceptability of robotic assistants in the Sterile Processing Department, and the impact of such robots on SPD-technician workloads, taking inspiration from such studies conducted with nursing robots like ARNA and Moxi \cite{sharafianardakani2025hospital, danbury2023moxi, shaw2025physical}.}

\textcolor{black}{Finally, robotic manipulation, transport and inspection tasks with potentially contaminated and sharp instruments around human SPD staff inherently introduce safety concerns. Authors in \cite{reardon2015towards} highlight the importance of safety in HRI for sterile processing, proposing perception and manipulation policies for Baxter and PowerBot robots in a sterilization room to monitor the environment and send out safety signals to humans in case of potential danger. However, much future research is needed to quantify and address these concerns, particularly adapting methods from studies in safe workspace design, safety watchdog signals, and anomaly detection in food preparation and robot feeding tasks \cite{wright2024safely, nanavati2025lessons, park2018multimodal}.}

\subsection{\textcolor{black}{Robot Design Solutions for Decontamination}}\label{sec:future-directions-decon}
\textcolor{black}{Finally, a large open-space for robotics in the Sterile Processing Department is in the decontamination area, where wet and soiled instruments undergo hand-washing and cleaning. Robots used to open and disassemble soiled trays can be tremendously helpful in reducing SPD workload in decontamination tasks, and could protect SPD staff from HAIs and risks from accidental contact with sharps. It would be interesting to adapt recent works on novel gripper designs and policies for manipulating soiled kitchen utensils for surgical instrument decontamination applications \cite{kuppuswamy2020soft, ruotolo2020distal}.}

A \textcolor{black}{major hurdle} in introducing robots into the contaminated side of the SPD (the space in SPD where contaminated instruments are received, sorted and cleaned) is the risk of the robot itself becoming a cause of contamination. The authors in~\cite{heibeyn2024decontamination} researched on the hygienic design of robotic grippers and proved that specific designs can be cleaned in standard washer-disinfectors. Future work can establish design standards for self-decontaminating robots that can withstand harsh chemical and thermal sterilization cycles without disassembly.
\section{Conclusion}
\label{sec:conclusion}
This narrative review examined the role of robotics and automation in the SPD, a critical yet persistently under-automated component of hospital operations.
While robotic systems are now deeply integrated into the OR, only a handful of works directly address SPD workflows or are evaluated in authentic SPD environments. 
Much of the relevant literature originates from adjacent domains such as surgical robotics, robotic scrub nurses and demonstrates capabilities that could be adapted to SPD with modest modifications. This review focused on identifying works not only directly applicable in SPD but also contextualizing transferable technologies across various SPD stages. A key finding is that existing research overwhelmingly addresses isolated technical components without considering SPD-specific constraints such as contamination risk, hygiene, functional inspection requirements, semi-automated interactions with SPD technicians through HRI, process-level coordination, or end-to-end workflows. 
While automation to some extent exists in sterile processing, robotic systems have yet to be systematically integrated, especially for tasks including perception, manipulation and coordination that dominate SPD workload. This review brings valuable insights on the current landscape, identifies transferable technologies at various stages, and outlines focused directions toward scalable and clinically meaningful robotic automation of sterile processing workflow.

\bibliographystyle{IEEEtran}
\bibliography{ref, ref-invivo}

\end{document}